\documentclass{article}

\usepackage[preprint]{neurips_2026}

\usepackage[utf8]{inputenc}
\usepackage[T1]{fontenc}
\usepackage{hyperref}
\usepackage{url}
\usepackage{booktabs}
\usepackage{amsfonts}
\usepackage{amsmath}
\usepackage{amssymb}
\usepackage{nicefrac}
\usepackage{microtype}
\usepackage{xcolor}
\usepackage{graphicx}
\usepackage{multirow}
\usepackage{bm}
\usepackage{comment}
\usepackage{tikz}
\usetikzlibrary{shapes.geometric, arrows.meta, positioning, calc, fit, backgrounds, shadows}

\newcommand{\sysname}{\textsc{RecThry}}
\newcommand{\randparam}{\textsc{Rand-HPO}}
\newcommand{\stochllm}{\textsc{Best-of-N}}
\newcommand{\localgreedy}{\textsc{Greedy-Agent}}
\newcommand{\heuradaptive}{\textsc{Evo-Agent}}

\title{Open-Ended Autonomous Model Research for Recommendation Systems}

\author{%
  \textbf{Ziqi Chen} \quad \textbf{Mohamed Hammad} \\
  Google \\
  \texttt{\{zqchen, mibra\}@google.com}
}

\begin{document}
\maketitle

\begin{abstract}
We present \sysname{} (Recommendation Three-tier Hypothesis-driven Research
system), an autonomous agent for open-ended model development in recommender
systems. 
Most LLM research agents are driven by a scalar search signal: the score determines whether the search is progressing or stagnating, and thus what to explore next.
Yet recommender-model trials are costly, and a score reflects not only the underlying idea but also its implementation, training configuration, and evaluation noise.
A low score can therefore obscure a promising idea, while a high score need not indicate a genuine improvement.
\sysname{} is instead driven by explicit hypotheses: scores no longer decide what to explore next, but serve as evidence from individual trials that strengthens or weakens the hypotheses they test.
It uses three levels of abstraction: \emph{hypotheses} about what limits model performance, \emph{ideas} that describe concrete interventions to test those hypotheses, and executable \emph{candidates} that pair an implementation with a specific training configuration. 
To address the training-time bottleneck of recommendation models, \sysname{} operates in a \emph{batch-wise} loop: in each round, it applies explicit modeling operators to propose a coordinated batch of new ideas and candidates from existing ones, evaluates them in parallel for high throughput, and synthesizes the batch outcomes to update hypotheses.
A shared \emph{lineage graph} records the transitions through these operators and links trial outcomes to candidates, ideas, and hypotheses, providing structured memory for reasoning across rounds.
This structure enables the agent to reason across rounds and makes the entire search process interpretable and controllable for human researchers to steer subsequent exploration by adding or revising hypotheses and ideas.
With 250 trials per benchmark across three public benchmarks, \sysname{} is
the best-performing LLM-based agent on two sequential retrieval tasks while remaining competitive on one watch-time prediction task. 
Beyond public benchmarks, we have also applied \sysname{} to a production recommendation model, where it discovered modeling changes that improved its performance.
\end{abstract}

\section{Introduction}
\label{sec:intro}

Machine learning engineering (MLE) is an iterative empirical process: practitioners form hypotheses about modeling bottlenecks, modify source code, diagnose training dynamics, and fold the findings into the next design. Large language model (LLM) agents have recently shown promise in automating parts of this loop, from Kaggle-style problem solving to end-to-end paper writing~\cite{huang2023mlagentbench,lu2024aiscientist,chan2025mlebench,yamada2025aiscientistv2,jiang2025aide}. A common approach is \emph{search-signal-driven}: agents expand trees of code edits~\cite{jiang2025aide} or evolve programs~\cite{romera2024funsearch,novikov2025alphaevolve,yan2026pacevolve}, using performance metrics to guide decisions such as which parent to expand, which operator to apply, or where to allocate the remaining budget.
A low score or a performance plateau may prompt an agent to backtrack or attempt crossover. While these are useful search heuristics, reacting directly to performance trajectories does not explain \emph{why} a trial succeeded or failed, nor what the next experiment is meant to resolve. In contrast, human researchers do not choose their next action simply because a metric improved or plateaued; they analyze experimental outcomes, summarize recurring patterns, and distill conclusions before designing the next intervention. This distinction is critical in recommender model development, where training runs are costly and offline metrics are noisy. We highlight three challenges in using LLM research agents for this setting:
\begin{enumerate}
    \item \textbf{Designing diagnostic follow-up experiments.}
    A low validation score can stem from a flawed modeling idea, an implementation bug, suboptimal training hyperparameters, or evaluation noise. To improve performance of follow-up experiments, an agent might select targeted comparisons that disambiguate these failure modes rather than simply sampling another variant.
    \item \textbf{Synthesizing evidence across branches.}
    While a search tree tracks code lineage, lineage alone does not reveal which trials test the same hypothesis or which questions remain open. Agents must aggregate findings across parallel---and even abandoned---branches so that informative negative or partial results are not lost.
    \item \textbf{Allocating budget across research directions.}
    Current candidate rankings reflect realized performance rather than remaining headroom. Agents must balance refining a well-tuned incumbent against exploring under-tuned alternatives whose lower scores may reflect insufficient tuning rather than weaker potential.
\end{enumerate}

We introduce \sysname{} (Recommendation Three-tier Hypothesis-driven Research System), an autonomous, \emph{hypothesis-driven} research agent designed around these challenges.
Because recommender model iteration is primarily bottlenecked by model training time rather than agent planning, \sysname{} operates in a \textbf{batch-wise} loop to maximize experimental throughput, evaluating a coordinated batch of candidates in parallel at each iteration.
Instead of letting raw performance scores directly determine search actions, \sysname{} organizes the research state and batch-level control loop into three tiers:
\textbf{hypotheses} (natural-language claims about modeling bottlenecks),
\textbf{ideas} (concrete modeling or training interventions proposed to test a hypothesis), and
\textbf{candidates} (concrete, executable trial specifications derived from an idea).
At the hypothesis tier, a \emph{Hypothesis Manager} maintains a bounded pool of active hypotheses from accumulated empirical evidence, updating their states (e.g., \textsc{Active}, \textsc{Weakened}, \textsc{Saturated}) under predefined safeguard rules: a single failed idea cannot trigger archiving, and implementation failures stay isolated at the candidate tier rather than penalizing the underlying hypothesis.
An \emph{Intervention Researcher} then allocates the next batch across the idea and candidate tiers---turning active hypotheses into multiple ideas via four structured operators (\textsc{Explore}, \textsc{Refine}, \textsc{Compose}, and \textsc{Tune}) to balance incumbent refinement with under-tuned directions, and deriving a batch of concrete candidates specifying each trial's base model and experimental plan.
Finally, parallelized sandboxed coding subagents implement and evaluate the batch of candidates in parallel.
Together, this three-tier hierarchy enables both structured scientific reasoning across abstraction levels and a unified memory that stores and organizes all experimental trials.

Organizing the search into three tiers and explicitly modeling transitions via the above structured operators enables \sysname{} to incrementally build a \emph{research lineage graph}.
Hypotheses link to their testing ideas and executable candidates, while typed operators connect ideas across iterations---\textsc{Explore} starts a new conceptual root on a chosen base model, \textsc{Refine} and \textsc{Tune} extend conceptual \emph{parents}, and \textsc{Compose} merges branches via multi-parent edges---organizing all ideas and experimental trials into a structured, traceable trajectory.
This explicit lineage graph yields two structural advantages for memory and human-agent collaboration.
First, it captures multi-granularity reasoning and conclusions: candidates record concrete execution outcomes, ideas aggregate these outcomes to judge whether a specific intervention works, and hypotheses group related ideas to reason about entire modeling directions.
Second, because every research step is preserved as an action-linked transition, the lineage graph visualizes the entire search trajectory in a human-interpretable way, giving human researchers both \emph{interpretability}---making model gains and the agent's in-loop inferences directly traceable and auditable---and \emph{controllability}, through deterministic lifecycle safeguards as well as direct intervention to inspect progress, prune branches, or inject new hypotheses.
By externalizing this hierarchical memory into the persistent lineage graph, \sysname{} keeps all planning agents stateless across batches and thus enables \emph{long-horizon research} over hundreds of trials without context overflow or loss of early evidence.
Below we summarize our contributions:
\begin{itemize}
    \item \textbf{Batch-wise Hypothesis-driven Research Agent:} We propose a three-tier framework (\emph{hypotheses}, \emph{ideas}, and \emph{candidates}) for recommender modeling that shifts from score-driven search to systematic, hypothesis-guided experiment design. Operating in parallel batches to overcome training-time bottlenecks, a \emph{Hypothesis Manager} safeguards active claims against isolated implementation failures while an \emph{Intervention Researcher} allocates targeted follow-up experiments to resolve modeling bottlenecks.  
    \item \textbf{Externalized Lineage Graph:} We introduce an externalized, operator-labeled research lineage graph constructed via structured transitions (\textsc{Explore}, \textsc{Refine}, \textsc{Compose}, \textsc{Tune}). This graph supports multi-granularity reasoning across parallel and abandoned branches, ensuring stateless long-horizon scalability without context loss, while providing human-interpretable auditability and control.
    \item \textbf{Empirical Recommendation Gains:} We demonstrate substantial performance gains on recommendation benchmarks including KuaiRand-27K and KuaiRand-1K. This demonstrates the value of cross-branch composition and explicit structured operators that search-signal driven agents may not have.
\end{itemize}

\section{Related Work}
\label{sec:related_work}

\paragraph{Autonomous Research Discovery.}
Automating code, algorithm, and policy discovery through large language models (LLMs) has emerged as a powerful paradigm for open-ended search. 
Systems like FunSearch~\cite{romera2024funsearch} and AlphaEvolve~\cite{novikov2025alphaevolve} iteratively evolve functional programs by pairing LLM-generated proposals with automated evaluation harnesses and persistent program databases. 
Subsequent works have optimized this process by improving sample efficiency and proposal diversity---introducing fitness-and-novelty-based parent selection to prune near-duplicate candidates~\cite{lange2025shinkaevolve}, utilizing progress-aware memories with backtracking~\cite{yan2026pacevolve}, or dynamically adapting search strategies through meta-evolutionary loops as seen in EvoX~\cite{liu2026evox} and the hierarchical adaptive controller of AdaEvolve~\cite{cemri2026adaevolve}. 
However, these frameworks remain \emph{search-signal-driven} over flat program pools: they react directly to metric progress or stagnation to trigger the next search move, without capturing the scientific reasoning behind each edit. 
In contrast, \sysname{} restructures both the search memory and the reasoning process itself through a three-tier hierarchy (\emph{hypotheses}, \emph{ideas}, and \emph{candidates}) and explicit transition operators (\textsc{Explore}, \textsc{Refine}, \textsc{Compose}, \textsc{Tune}). 
Rather than reacting mechanically to performance trajectories, \sysname{} adopts a human-like scientific workflow over a persistent research lineage graph---analyzing, summarizing, and synthesizing multi-granularity evidence across branches to update hypotheses before designing the next experiment.

\paragraph{Agents for ML Engineering and Recommender Model Design.}
Benchmarks such as MLAgentBench~\cite{huang2023mlagentbench} and MLE-bench~\cite{chan2025mlebench} evaluate agents that write, debug, and iterate on training code. Early frameworks explore solution spaces via tree search (AIDE~\cite{jiang2025aide}) or multi-agent collaboration (AutoKaggle~\cite{li2024autokaggle}, CoMind~\cite{deng2025comind}). More recent MLE agents introduce structured refinement and long-horizon memory: R\&D-Agent~\cite{yang2025rdagent} decouples hypothesis proposal from code development; MLE-STAR~\cite{nam2025mlestar} performs ablation-guided refinement over individual pipeline blocks; ML-Master~\cite{liu2025mlmaster} integrates parallel tree exploration with scoped reasoning memory; and MLEvolve~\cite{du2026mlevolve} extends tree search to progressive Monte Carlo graph search with retrospective memory.

In recommender systems specifically, automated model design has evolved from neural architecture search over predefined operator spaces to LLM-driven agentic frameworks deployed on production models. Recent industrial systems emphasize lifecycle orchestration and execution harnesses: AutoModel~\cite{zhang2026automodel} coordinates agents for feature management and paper-driven model reproduction; Self-Evolving Recommendation System~\cite{wang2026selfevolving} pairs high-frequency offline optimization with online deployment around a shared experiment journal; RecEvolve~\cite{pan2026recevolve} runs closed-loop knowledge-driven optimization on production two-tower retrieval; Auto-RecSys~\cite{li2026autorecsys} addresses multi-day training via distributed asynchronous execution, cross-server memory, and operational playbooks.

\sysname{} differs from these lines of work along two axes.
First, general MLE agents typically target self-contained Kaggle-style tasks and steer search using scalar scores and unstructured caches.
In contrast, \sysname{} is built for iterative, training-bottlenecked recommender development.
It evaluates coordinated batches in parallel and replaces score-driven control with a bounded pool of hypotheses governed by deterministic evidence rules.
Second, within recommender model design, recent industrial agents primarily focus on execution harnesses, deployment loops, and score-based selection backed by flat journals or failure blocklists.
Such flat tracking makes them prone to revisiting failed directions and obscures why a trial succeeded or failed.
\sysname{} instead formalizes the reasoning layer itself.
It isolates implementation bugs at the candidate tier, aggregates evidence across parallel and abandoned branches, and logs every operator-typed transition in an explicit lineage graph for auditable, human-steerable discovery.

\section{Methodology}
\label{sec:methodology}

\begin{figure*}[t]
\centering
\begin{minipage}[b]{0.68\textwidth}
    \centering
    \includegraphics[width=\linewidth, height=0.35\textheight, keepaspectratio]{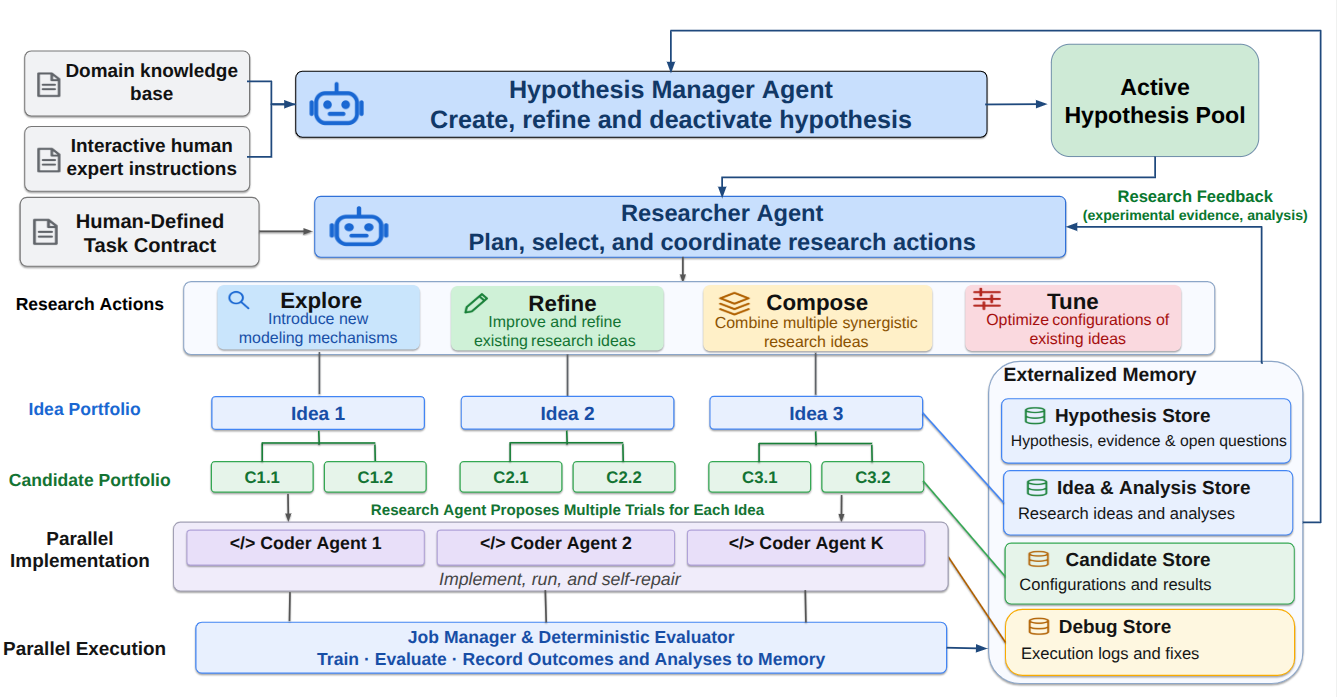}\\[4pt]
    {\footnotesize \textbf{(a)} System architecture of \sysname{}}
\end{minipage}%
\hfill%
\begin{minipage}[b]{0.30\textwidth}
    \centering
    \newcommand{\trial}[1]{{\setlength{\fboxsep}{1.5pt}\fcolorbox{gray!60}{white}{\scriptsize\texttt{#1}}}}%
    \resizebox{\linewidth}{!}{%
    \begin{tikzpicture}[
        >=Stealth,
        font=\sffamily\small,
        nodebox/.style={
            draw, rounded corners=4pt, line width=1.0pt,
            align=center, fill=white,
            text width=2.25cm, minimum height=1.15cm, inner sep=3.5pt,
            drop shadow={opacity=0.08, shadow xshift=0.6pt, shadow yshift=-0.6pt}
        },
        initnode/.style={nodebox, draw=gray!70!black, fill=gray!8, text width=2.6cm, minimum height=0.72cm},
        explore/.style={nodebox, draw=blue!65!cyan, fill=blue!6},
        refine/.style={nodebox, draw=teal!75!black, fill=teal!6},
        compose/.style={nodebox, draw=orange!85!black, fill=orange!8},
        tune/.style={nodebox, draw=red!75!black, fill=red!6},
        batchlabel/.style={font=\sffamily\bfseries\small, text=gray!75!black, anchor=east},
        baseedge/.style={->, dashed, gray!75!black, line width=1.05pt},
        parentedge/.style={->, gray!30!black, line width=1.15pt},
        legendbox/.style={draw, rounded corners=2.5pt, line width=0.9pt, minimum width=1.45cm, minimum height=0.45cm, font=\sffamily\scriptsize\bfseries, inner sep=2pt}
    ]
    \node[font=\sffamily\bfseries\normalsize, align=center] (title) at (0, 2.55) {
        Research Lineage Graph ($\mathcal{G}_{\text{DAG}}$)
    };
    \node[legendbox, draw=blue!65!cyan, fill=blue!6]      (lg1) at (-2.7, 1.82) {Explore};
    \node[legendbox, draw=teal!75!black, fill=teal!6]     (lg2) at (-0.9, 1.82) {Refine};
    \node[legendbox, draw=orange!85!black, fill=orange!8] (lg3) at ( 0.9, 1.82) {Compose};
    \node[legendbox, draw=red!75!black, fill=red!6]       (lg4) at ( 2.7, 1.82) {Tune};
    \node[inner sep=0pt] (lg5a) at (-3.55, 1.18) {};
    \draw[baseedge]   (-3.55, 1.18) -- (-2.90, 1.18) node[right, font=\sffamily\scriptsize, text=black] (lg5) {Explore base};
    \draw[parentedge] (-0.75, 1.18) -- (-0.10, 1.18) node[right, font=\sffamily\scriptsize, text=black] (lg6) {Parent};
    \node[font=\sffamily\scriptsize, text=black, anchor=west] (lg7) at (1.15, 1.18) {\trial{C1.1}\;Candidate};
    \foreach \lbl/\y in {Start/0.0, B0/-1.65, B1/-3.35, B2/-5.05, B3/-6.75, B4/-8.45} {
        \node[batchlabel] at (-4.05, \y) {\lbl};
    }
    \begin{scope}[on background layer]
        \node[draw=gray!25, fill=gray!3, rounded corners=3pt, inner sep=4pt,
              fit=(lg1) (lg2) (lg3) (lg4) (lg5a) (lg5) (lg6) (lg7)] {};
        \foreach \y in {0.0, -1.65, -3.35, -5.05, -6.75, -8.45} {
            \draw[gray!20, dotted, line width=0.7pt] (-3.95, \y) -- (3.95, \y);
        }
    \end{scope}
    \node[initnode] (init) at (0.0, 0.0) {\textbf{Initial Model} ($c_0$)};
    \node[explore] (i1) at (-2.65, -1.65) {\textbf{Idea 1}\;\textcolor{blue!70!black}{\footnotesize\texttt{[H1]}}\\[3pt]\trial{C1.1}\;\trial{C1.2}};
    \node[explore] (i2) at ( 0.00, -1.65) {\textbf{Idea 2}\;\textcolor{blue!70!black}{\footnotesize\texttt{[H2]}}\\[3pt]\trial{C2.1}\;\trial{C2.2}};
    \node[explore] (i3) at ( 2.65, -1.65) {\textbf{Idea 3}\;\textcolor{blue!70!black}{\footnotesize\texttt{[H3]}}\\[3pt]\trial{C3.1}\;\trial{C3.2}};
    \node[refine]  (i4) at (-2.65, -3.35) {\textbf{Idea 4}\;\textcolor{teal!80!black}{\footnotesize\texttt{[H1]}}\\[3pt]\trial{C4.1}\;\trial{C4.2}};
    \node[refine]  (i5) at ( 0.00, -3.35) {\textbf{Idea 5}\;\textcolor{teal!80!black}{\footnotesize\texttt{[H2]}}\\[3pt]\trial{C5.1}\;\trial{C5.2}};
    \node[compose, text width=2.55cm] (i6) at ( 1.35, -5.05) {\textbf{Idea 6}\;\textcolor{orange!85!black}{\footnotesize\texttt{[H2+H3]}}\\[3pt]\trial{C6.1}\;\trial{C6.2}};
    \node[compose, text width=2.85cm] (i7) at (-0.95, -6.75) {\textbf{Idea 7}\;\textcolor{orange!85!black}{\footnotesize\texttt{[H1+H2+H3]}}\\[3pt]\trial{C7.1}\;\trial{C7.2}};
    \node[explore] (i8) at ( 2.65, -6.75) {\textbf{Idea 8}\;\textcolor{blue!70!black}{\footnotesize\texttt{[H4]}}\\[3pt]\trial{C8.1}\;\trial{C8.2}};
    \node[tune, text width=2.75cm] (i9) at (-0.95, -8.45) {\textbf{Idea 9}\;\textcolor{red!75!black}{\footnotesize\texttt{[Tune $\Phi$]}}\\[3pt]\trial{C9.1}\;\trial{C9.2}\;\trial{C9.3}};
    \draw[baseedge]   (init.south) -- ++(0, -0.30) -| (i1.north);
    \draw[baseedge]   (init.south) -- (i2.north);
    \draw[baseedge]   (init.south) -- ++(0, -0.30) -| (i3.north);
    \draw[parentedge] (i1.south) -- (i4.north);
    \draw[parentedge] (i2.south) -- (i5.north);
    \draw[parentedge] (i5.south) to[out=-90, in=115] ([xshift=-0.45cm]i6.north);
    \draw[parentedge] (i3.south) to[out=-90, in=65]  ([xshift= 0.45cm]i6.north);
    \draw[parentedge] (i4.south) to[out=-90, in=120] ([xshift=-0.50cm]i7.north);
    \draw[parentedge] (i6.south) to[out=-110, in=60] ([xshift= 0.50cm]i7.north);
    \draw[baseedge]   (i6.south) to[out=-70, in=90]  (i8.north);
    \draw[parentedge] (i7.south) -- (i9.north);
    \end{tikzpicture}%
    }\\[4pt]
    {\footnotesize \textbf{(b)} Conceptual lineage graph ($\mathcal{G}_{\text{DAG}}$)}
\end{minipage}

\caption{\textbf{Overview of \sysname{}.} \textbf{(a) System architecture:} An evidence-driven, batch-wise closed loop that operationalizes the three-level hierarchy ($\mathcal{H} \to \mathcal{I} \to \mathcal{R}$), separating macro-level hypothesis management and operator-based idea planning ($o \in \mathcal{O}$) from parallel sandboxed candidate execution under a synchronized feedback barrier. \textbf{(b) Conceptual research lineage graph ($\mathcal{G}_{\text{DAG}}$):} Rows \texttt{B0}--\texttt{B4} denote synchronized batches, node colors denote the generating operator (\textsc{Explore}, \textsc{Refine}, \textsc{Compose}, or \textsc{Tune}) with target hypotheses in brackets, and inner badges (\texttt{C$k$.$j$}) represent multiple candidate trials instantiated from the same idea. Solid arrows denote conceptual parent inheritance ($\mathcal{P}$), while dashed gray arrows denote physical execution bases ($c_{\text{base}}$) for independent \textsc{Explore} roots (e.g., Idea~8 built on Idea~6 without inheriting its parent edges).}
\label{fig:system_architecture}
\end{figure*}

We consider the problem of autonomous model discovery in modern recommendation systems. Standard program synthesis agents typically formulate model optimization as an unconstrained search over raw code diffs guided directly by validation scalars~\cite{novikov2025alphaevolve,yan2026pacevolve}.
However, in recommendation workloads, raw empirical signals are noisy and non-monotonic: architectural interventions frequently degrade metrics due to minor optimization artifacts (e.g., learning rate mismatch or transient numerical instability), while non-causal implementations can artificially inflate performance through evaluation loopholes~\cite{lu2024aiscientist}.
To decouple qualitative modeling concepts from code-level implementation artifacts, \sysname{} structures the discovery process as a hierarchical, hypothesis-driven state space. In this section, we formulate the optimization problem, define our three-level conceptual decomposition, and detail the batch-wise search mechanics.

\subsection{Problem Formulation and Design Philosophy}
\label{subsec:formulation}

Let $\mathcal{C}$ denote the space of valid model codebases, and let $\mathcal{D} = (\mathcal{D}_{\text{train}}, \mathcal{D}_{\text{test}})$ represent the evaluation datasets. The automated discovery process operates under a strict budget of $K$ physical executions, managed by an external distributed job scheduler.

Rather than searching directly over unconstrained program mutations where qualitative modeling intent, architectural topology, and code-level hyperparameters are conflated, \sysname{} structures each experimental inquiry across three explicit abstraction levels. We formalize this hierarchical, hypothesis-driven state space using a structured one-to-many dependency mapping ($\mathcal{H} \to \mathcal{I} \to \mathcal{R}$):

\begin{enumerate}
    \item \textbf{Hypothesis Space ($\mathcal{H}$, Level 1):} Qualitative, natural-language propositions $h \in \mathcal{H}$ capturing domain-specific modeling bottlenecks (e.g., temporal dynamics or representation capacity). These represent high-level scientific beliefs about why a model's performance plateaus.

    \item \textbf{Idea Space ($\mathcal{I}$, Level 2):} Qualitative modeling blueprints that translate active hypotheses into concrete architectural or training interventions. An idea $i \in \mathcal{I}$ is generated by applying a hypothesis-conditioned modeling operator $o \in \mathcal{O}$ to an active hypothesis $h \in \mathcal{H}$, a (possibly empty) set of conceptual parent ideas $\mathcal{P} \subset \mathcal{I}$, and an execution base codebase $c_{\text{base}} \in \mathcal{C}$:
    \begin{equation}
    \label{eq:operator}
    \mathcal{O}: \mathcal{H} \times 2^{\mathcal{I}} \times \mathcal{C} \to \mathcal{I}, \qquad i = o(h, \mathcal{P}, c_{\text{base}}) = \left( c_{\text{base}}, \Phi \right),
    \end{equation}
    where $\Phi$ specifies the qualitative mechanism attributes and abstract tuning axes (e.g., a continuous \emph{gating temperature} regime rather than hard-coded floating-point values). Here $\mathcal{P} = \varnothing$ for \textsc{Explore} (which selects $c_{\text{base}}$ flexibly as in Section~\ref{subsec:other_designs}), $|\mathcal{P}| = 1$ for \textsc{Refine} and \textsc{Tune}, and $|\mathcal{P}| \ge 2$ for \textsc{Compose}, with $c_{\text{base}}$ inherited from $\mathcal{P}$ for non-root operators.

    \item \textbf{Candidate Space ($\mathcal{R}$, Level 3):} Concrete parameterizations and modular implementation variants instantiated from qualitative ideas. To decouple conceptual design from hyperparameter sensitivity, an idea $i \in \mathcal{I}$ maps to one or more executable candidates $r \in \mathcal{R}$:
    \begin{equation}
    \label{eq:candidate}
    r = \left( i, \theta \right),
    \end{equation}
    where $\theta$ is a structured assignment binding the abstract tuning axes $\Phi$ to a specific numerical configuration or modular implementation route.
\end{enumerate}

To evaluate a candidate, the specification $r$ is translated by a sandboxed coding subagent $\mathcal{G}(r) \to c' \in \mathcal{C}$ into concrete program diffs $\Delta c$ and launch configurations. The resulting model is trained on $\mathcal{D}_{\text{train}}$, yielding its empirical performance $M(\mathcal{G}(r); \mathcal{D}_{\text{test}})$.

\paragraph{Design Philosophy: Autonomy as Structured Thinking Aloud.}
Existing autonomous ML research agents~\cite{jiang2025aide,novikov2025alphaevolve,yamada2025aiscientistv2,toledo2026thinkagain} primarily structure exploration as code-centric tree search or evolutionary program mutation. In those paradigms, planning, failure attribution, and search-steering decisions are typically managed implicitly within the active conversational rollout or tied directly to code-level diff histories.

In contrast, \sysname{} organizes the discovery trajectory around the \emph{structured thinking aloud} paradigm, explicitly separating qualitative scientific inquiry from program-level code generation. Rather than managing search history inside continuous dialogue, all conceptual beliefs, lineage relationships, and empirical milestones are externalized into machine-readable state ledgers on disk. Under this paradigm, our agents operate strictly stateless under three core design invariants:
\begin{enumerate}
    \item \textbf{Decoupled Lineage and Hypothesis Tracking:} Lineage ancestry is managed via an external genealogy DAG, allowing code-level exploration to backtrack or branches to merge via multi-parent crossovers without losing high-level hypothesis progress.
    \item \textbf{Systematic Evidence Attribution:} Empirical outcomes from concrete candidate runs deterministically update the lifecycle of qualitative hypotheses in external ledgers, ensuring that post-reversion trials are actively directed toward unverified modeling subspaces.
    \item \textbf{Clean Execution Boundaries:} Low-level compilation and runtime diagnostics are isolated within the coding tier, preventing execution anomalies from polluting or prematurely falsifying qualitative scientific reasoning.
\end{enumerate}

\subsection{The Three-Level Research Hierarchy and Agent Roles}
\label{subsec:hierarchy}

To execute model discovery without reasoning drift, \sysname{} enforces a strict functional division of labor across the three spaces defined in Section~\ref{subsec:formulation}, decoupling abstract scientific directions and structural blueprints from code compilation and physical execution (Figure~\ref{fig:system_architecture}):

\paragraph{Level 1: Qualitative Hypothesis Space ($\mathcal{H}$) \& The Hypothesis Manager.}
The primary motivation for isolating a qualitative hypothesis space is to align autonomous exploration with human scientific methodology, which naturally begins with a core bottleneck belief and derives multiple potential solutions.
In complex model discovery, human scientists group similar modeling ideas under shared conceptual motivations to draw more generalizable conclusions.
For instance, multiple distinct structural designs---ranging from residual scaling to feature normalization---may all stem from the shared belief that \emph{``sequence representations are biased toward highly frequent repeat items.''}
To implement this paradigm, the \textbf{Hypothesis Manager} acts as the macro-strategic reasoning agent, dynamically curating a compact, bounded portfolio of qualitative bottleneck propositions:
\begin{equation}
\label{eq:hypothesis_pool}
\mathcal{H}_t = \{h_1, h_2, \dots, h_m\} \subset \mathcal{H},
\end{equation}
where each $h \in \mathcal{H}_t$ is an abstract scientific belief formulated in natural language. Operating strictly at batch boundaries, the Hypothesis Manager audits accumulated evidence ledgers, updates hypothesis lifecycle states $s(h) \in \{\textsc{Open}, \textsc{Active}, \textsc{Weakened}, \textsc{Saturated}, \textsc{Archived}\}$, and introduces new qualitative propositions to resolve emerging empirical bottlenecks (detailed in Appendix~\ref{app:hypothesis_lifecycle}).
By maintaining this independent qualitative layer, \sysname{} ensures that similar modeling proposals are systematically grouped under shared motivations and exhibit conceptual resilience across alternative implementations.

\paragraph{Level 2: Idea Space ($\mathcal{I}$) \& The Intervention Researcher.}
Once the active hypothesis portfolio $\mathcal{H}_t$ is established at Level 1, the Idea Space translates these abstract bottleneck beliefs into structural modeling blueprints.
In deep learning research, a conceptually sound model design ($i \in \mathcal{I}$) targeting a hypothesis naturally spans multiple configuration and hyperparameter regimes.
Evaluating a new mechanism through a single codebase execution therefore tests only one potentially suboptimal point in that space; if design planning and parameterization are conflated into a flat tier, promising concepts risk premature rejection due to uncalibrated initial hyperparameters.
Level 2 resolves this by delegating tactical architectural design to the \textbf{Intervention Researcher}, which operates on a purely qualitative plane and emits idea blueprints $i = o(h, \mathcal{P}, c_{\text{base}}) = (c_{\text{base}}, \Phi)$ (Eq.~\ref{eq:operator}) targeting $h \in \mathcal{H}_t$ via structured operators $o \in \mathcal{O}$ over parent ideas $\mathcal{P} \subset \mathcal{I}$.

\paragraph{Level 3: Candidate Space ($\mathcal{R}$) \& Coding Subagents.}
The Candidate Space operationalizes the qualitative search frontier by instantiating each blueprint $i \in \mathcal{I}$ into one or more formal candidate specifications $r = (i, \theta) \in \mathcal{R}$ (Eq.~\ref{eq:candidate}) that bind abstract tuning axes $\Phi$ to concrete numerical regimes or modular implementation routes.
By representing candidates as structured specifications, \sysname{} establishes a strict compilation boundary prior to hardware training: each $r$ is translated by a sandboxed coding subagent $\mathcal{G}(r) \to c' \in \mathcal{C}$ into syntactically valid diffs $\Delta c$ and launch configurations.
Consequently, downstream syntax errors, tensor shape mismatches, and runtime crashes remain isolated within the execution tier as implementation failures rather than polluting or prematurely falsifying qualitative scientific reasoning at Levels 1 and 2.

\subsection{Structured Modeling Operators and Architectural Synthesis}
\label{subsec:operators}

To operationalize search within the decoupled state spaces, \sysname{} coordinates macro-strategic steering by the Hypothesis Manager with micro-tactical modeling by the Intervention Researcher through a structured, dual-tier operator hierarchy.

\paragraph{Macro Strategic Steering: Hypothesis Manager Actions.}
At batch synchronization points, the \textbf{Hypothesis Manager} acts as the campaign's strategic director, primarily tasked with dynamically maintaining and evolving the active qualitative hypothesis pool $\mathcal{H}_t$.
Rather than evaluating empirical results in isolation, the manager ingests three distinct streams of context to guide its macro-level steering:
\begin{itemize}
    \item \textbf{Empirical Search Trajectory:} Audits completed trial metrics, debugging diagnostics, and relative lift progress logged across all historical batches in the persistent evidence ledger.
    \item \textbf{Domain Knowledge Base:} Integrates established recommendation principles, classic structural paradigms, and literature-derived design priors to prevent reinventing historically plateaued archetypes.
    \item \textbf{Human-in-the-Loop Suggestions:} Optionally ingests real-time conceptual guidance, domain constraints, or intuitive directions injected by human expert supervisors during the campaign.
\end{itemize}
Based on this multi-source synthesis, the manager executes formal portfolio actions---such as \textsc{Create\_H}, \textsc{Keep}, \textsc{Refine\_H}, \textsc{Archive}, and \textsc{Reactivate}---to dynamically expand, prune, or reprioritize active exploration directions. These lifecycle state transitions are governed strictly by deterministic invariants on disk, detailed in Appendix~\ref{app:hypothesis_lifecycle}.

\paragraph{Micro Tactical Modeling Operators.}
Conditioned on the active portfolio $\mathcal{H}_t$, the \textbf{Intervention Researcher} navigates the structural model space via four explicitly defined, hypothesis-conditioned modeling operators $o \in \{\textsc{Explore}, \textsc{Refine}, \textsc{Tune}, \textsc{Compose}\}$ to generate qualitative blueprints $i \in \mathcal{I}$:
\begin{itemize}
    \item $\textsc{Explore}(h, c_{\text{base}}) \to i_{\text{new}}$: Introduces a structurally new modeling mechanism targeting an unverified active hypothesis $h \in \mathcal{H}_t$, implemented on a base codebase $c_{\text{base}}$ selected by the researcher---either a confirmed model whose hypotheses are orthogonal to $h$, or the initial baseline (Section~\ref{subsec:other_designs}).
    \item $\textsc{Refine}(h, i_{\text{parent}}) \to i_{\text{new}}$: Applies localized, incremental modifications to a single parent idea ($|\mathcal{P}|=1$ where $\mathcal{P} = \{i_{\text{parent}}\} \subset \mathcal{I}$) to optimize and isolate marginal architectural gains under the target qualitative hypothesis $h$.
    \item $\textsc{Compose}(h, \mathcal{P}) \to i_{\text{new}}$: Combines distinct structural changes from two or more parent ideas ($|\mathcal{P}| \ge 2$ where $\mathcal{P} \subset \mathcal{I}$) into a single unified qualitative blueprint, leveraging their complementary components to produce synergistic gains.
    \item $\textsc{Tune}(h, i_{\text{parent}}) \to i_{\text{new}}$: Performs continuous hyperparameter search under a static parent idea ($|\mathcal{P}|=1$ where $\mathcal{P} = \{i_{\text{parent}}\} \subset \mathcal{I}$). This operator systematically sweeps continuous tuning axes $\Phi$ (e.g., gating temperatures) rather than hard-coded variables, primarily to optimize promising qualitative ideas and unlock their peak empirical performance.
\end{itemize}

\paragraph{Multi-Idea Synthesis via \textsc{Compose}.}
In modern recommender system pipelines, model capability is rarely governed by a single isolated parameter; rather, it is determined by the synergistic interaction across multiple coupled modeling dimensions, spanning input representations, sequential interaction topologies, and training loss objectives.
Consequently, single-track search agents~\cite{jiang2025aide} that restrict code propagation to single-parent lineages ($|\mathcal{P}|=1$) struggle to efficiently converge parallel discoveries without redundant re-exploration (such as combining a high-capacity Transformer interaction block discovered on branch $A$ with a calibrated listwise ranking objective discovered on branch $B$).
The \textsc{Compose} operator directly addresses this characteristic by enabling multi-parent crossover ($|\mathcal{P}| \ge 2$) to synthesize orthogonal modeling vectors. When executing a composition, the researcher is prompted to evaluate the conceptual and mechanical compatibility of these distinct changes---such as verifying tensor shape alignment and preventing loss gradient conflicts---while assigning clear, functional component roles to each parent codebase. Crucially, because these components reside in different modeling dimensions, the parents involved in a composition can perform either intra-hypothesis refinement or cross-hypothesis mechanism synthesis.

\subsection{Model Lineage Graph as Structured Search Memory}
\label{subsec:lineage}

To prevent agents from repeating past mistakes or losing track of historical insights during long-horizon research campaigns, \sysname{} maintains a persistent model lineage graph $\mathcal{G}_{\text{DAG}} = (\mathcal{I}_{\text{history}}, \mathcal{E}_{\text{provenance}})$. Instead of relying on conversational history---which quickly overflows the LLM's context window and leads to logical drift---this lineage DAG serves as a structured, externalized memory. This graph ensures the entire research trajectory is fully traceable and provides an interactive, visual control panel. Rather than managing past experiments as isolated codebases, both the agent and human experts can inspect, trace, and actively guide the search path through a connected, auditable network of modeling ideas.

Crucially, this lineage DAG is constructed automatically by tracking how modeling operators are executed over time. Every modeling idea $i \in \mathcal{I}_{\text{history}}$ acts as a node in the graph, and directed provenance edges $(i_{\text{parent}}, i_{\text{new}}) \in \mathcal{E}_{\text{provenance}}$ are created to map how new designs derive from previous ones. Within this graph structure:
\begin{itemize}
    \item \textsc{Explore} operations start fresh, creating independent root nodes with no parent edges.
    \item \textsc{Refine} and \textsc{Tune} operations record single-parent edges ($|\mathcal{P}|=1$) to track incremental structural changes or parameter tuning.
    \item \textsc{Compose} operations establish multi-parent edges ($|\mathcal{P}| \ge 2$) to capture how different modeling components are merged into a unified design.
\end{itemize}
By structuring experimental history in this way, the system can instantly audit past trials, automatically detect and remove duplicate proposals, and avoid wasting compute budget on known dead-ends.

This structured memory system provides four key practical advantages:
\begin{itemize}
    \item \textbf{Immunity to Context-Window Limits:} By saving the search history onto local storage, stateless agents can instantly retrieve and build upon early breakthroughs without losing context.
    \item \textbf{Low-Cost Experiment Pruning:} By traversing the graph, \sysname{} automatically flags redundant ideas and blocks trials that repeat historically failed approaches, saving valuable hardware budget.
    \item \textbf{Clear Causality Tracking:} The lineage DAG ensures that every single code-level change is directly linked to an explicit qualitative hypothesis and its generating operator.
    \item \textbf{Interactive Human Steering:} The clean graph structure makes it easy for human supervisors to inspect the model's evolution, insert new hypotheses, prune unproductive branches, or promote top-performing candidates.
\end{itemize}

\subsection{Other Search and Operational Designs}
\label{subsec:other_designs}

To bridge abstract, high-level scientific reasoning with deterministic accelerator scheduling and execution, \sysname{} incorporates two core operational and safeguard mechanisms.

\paragraph{Flexible Base Selection for Exploration.}
Unlike \textsc{Refine} and \textsc{Tune}, an \textsc{Explore} operation starts a new conceptual branch with no parent ($|\mathcal{P}|=0$).
Implementing new ideas strictly on the raw initial baseline $c_0$ puts them at a performance disadvantage against mature branches, whereas always building on the current champion risks pathway interference and locks the search into a single lineage.
To resolve this, \sysname{} decouples the physical execution \textbf{base} from the conceptual \textbf{parent}.
When exploring a new hypothesis $h_{\text{new}}$, the Intervention Researcher selects $c_{\text{base}}$ from either $c_0$ or any successfully evaluated model whose hypotheses do not overlap with $h_{\text{new}}$:
\begin{equation}
c_{\text{base}} \in \{c_0\} \,\cup\, \big\{\, c(i) \;:\; i \in \mathcal{I}_{\text{conf}},\ \mathcal{H}(i) \cap \{h_{\text{new}}\} = \varnothing \,\big\}.
\end{equation}
Deterministic schema validation enforces confirmed status and zero hypothesis overlap.
Within this valid set, the researcher prioritizes strong, simple, non-colliding bases to advance the frontier, while falling back to $c_0$ when testing radical changes in isolation or preserving lineage diversity.
Crucially, $c_{\text{base}}$ serves purely as an execution substrate: in the lineage graph $\mathcal{G}_{\text{DAG}}$, the new idea $i_{\text{new}}$ is still registered as an independent root node with zero incoming parent edges, preserving accurate scientific attribution.

\paragraph{Synchronized Batch-Wise Execution and Allocation.}
Because recommender model iteration is bottlenecked by model training time rather than LLM planning latency, \sysname{} executes search in synchronized batches of size $B$ (e.g., $B=10$) to maximize experimental throughput.
Rather than sampling trials independently, the Intervention Researcher constructs each batch as a \emph{coordinated portfolio} of ideas and candidates across active hypotheses: a single batch simultaneously allocates slots across operators (\textsc{Explore}, \textsc{Refine}, \textsc{Compose}, and \textsc{Tune}) and fans out multiple concrete candidates $r = (i, \theta)$ under the same idea to separate conceptual merit from hyperparameter sensitivity.
Once the batch of $B$ candidates is specified, a fleet of parallel coding sub-agents translates each candidate specification $r \in \mathcal{R}$ into an isolated codebase patch and resolves compilation errors independently before dispatching all $B$ trials concurrently to the Job Manager.
Crucially, \sysname{} enforces a \emph{synchronization barrier}: no partial metrics are surfaced to the planning tier until all $B$ trials reach a terminal state.
Compared to asynchronous streaming loops, synchronized batching prevents fast-finishing (often crashed or under-trained) runs from biasing subsequent planning, enables controlled side-by-side comparison across sibling candidates and competing hypotheses, and provides a clean checkpoint for updating the externalized lineage graph so all planning agents remain stateless across rounds.

\section{Experimental Setup}
\label{sec:experiments}

\subsection{Benchmarks}
\label{subsec:benchmarks}

All tasks freeze the training loop, evaluation semantics, and per-trial training budget; agents may modify only the candidate model code and launch flags.
\begin{itemize}
    \item \textbf{KuaiRand-1K (sequential retrieval).} Full-catalog next-item retrieval on KuaiRand~\cite{gao2022kuairand} with an HSTU backbone~\cite{hstu2024}, evaluated with previously seen items filtered. Performance is measured by a combined ranking score:
    \[
        2(2\,\mathrm{N@10} + \mathrm{N@50}) + (2\,\mathrm{R@10} + \mathrm{R@50}) + 10\,\mathrm{MRR},
    \]
    where $\mathrm{N@}K$ ($\mathrm{NDCG@}K$, Normalized Discounted Cumulative Gain) captures rank-sensitive top-$K$ accuracy, $\mathrm{R@}K$ ($\mathrm{Recall@}K$, equivalent to $\mathrm{HitRate@}K$ for single-target next-item prediction) measures whether the ground-truth item appears in the top $K$, and $\mathrm{MRR}$ (Mean Reciprocal Rank) measures the average inverse rank of the ground-truth item across the catalog. The weights emphasize top-10 precision and reciprocal rank while retaining top-50 recall coverage.
    \item \textbf{KuaiRand-27K (long-sequence retrieval).} The same retrieval task on the larger 27K-user split with maximum sequence length $1024$ and a linear-attention FuXi-Linear backbone~\cite{fuxilinear2026}, trained for $101$ epochs and evaluated under the same combined score.
    \item \textbf{KuaiRec (watch-time prediction).} Heavy-tailed watch-time regression on KuaiRec~\cite{gao2022kuairec} with an EGMN backbone~\cite{zhao2025egmn}. Performance is measured by the combined score $10\,\mathrm{XAUC} - \mathrm{MAE}$ (higher is better), where $\mathrm{XAUC}$ (eXtended AUC) evaluates pairwise ranking concordance between predicted and ground-truth continuous watch times, and $\mathrm{MAE}$ (Mean Absolute Error, in seconds) measures absolute duration prediction error; the factor of $10$ places ranking concordance and calibration error on a comparable scale.
\end{itemize}

\subsection{Baselines}
\label{subsec:baselines}

We compare \sysname{} with four baselines described below on all the above three tasks. 
More details about the above baselines are presented in Appendix~\ref{app:baselines}.
\begin{itemize}
    \item \textbf{\randparam{}}: non-LLM random search over launch flags (learning rate, width, depth, dropout, number of negatives, etc.) with a fixed model topology.
    \item \textbf{\stochllm{}}: independent one-step LLM edits of the initial model, without cross-trial feedback.
    \item \textbf{\localgreedy{}}: an LLM agent that observes only the current incumbent and makes greedy local edits.
    \item \textbf{\heuradaptive{}}: a single-tier evolutionary agent that explores from top candidates while rotating six fixed lenses (input representation, interaction topology, capacity, regularization, objective, and optimization).
\end{itemize}

\subsection{Protocol}
\label{subsec:protocol}

Every method receives $250$ trials in $25$ synchronized batches of $10$. Trials whose metrics are bit-identical to an earlier trial and infrastructure failures do not consume budget; failures caused by generated code do. Within each task, all LLM-based methods use the same LLM (Gemini 3.5 Flash) and identical hardware (TPU v5e-4) with the Google Antigravity agent harness, and each campaign is isolated from every other campaign's state and workspaces.

In \sysname{}, the Intervention Researcher dynamically allocates each batch of $10$ candidate slots across active hypotheses and ideas. Under the $250$-trial budget, each candidate executes a single training run; multi-candidate evaluation of promising ideas emerges naturally both within a batch and across batches via follow-up \textsc{Refine} and \textsc{Tune} slots. Scores are computed on the test split with one search run per method per task; to reduce selection bias, we additionally re-evaluate each method's champion under 5-fold cross-validation---user-disjoint on KuaiRand-1K and KuaiRand-27K, and interaction-level on KuaiRec (Section~\ref{subsec:cv}). Human steering is disabled in all benchmark campaigns.

\section{Experimental Results}
\label{sec:results}

We evaluate \sysname{} against all baselines on the three public recommendation tasks described above. For each task, we compare the best candidates discovered by each method both overall and under varying trial budgets. Additionally, we provide cumulative best-score curves across trials for all methods, along with \sysname{}'s champion lineages, in Appendix~\ref{app:lineages}.

\subsection{KuaiRand-1K}
\label{subsec:kuairand1k_analysis}

\begin{table*}[t]
\centering
\caption{\textbf{KuaiRand-1K: best candidate of each method} (seen items filtered). R@$K$ is Recall@$K$ (equal to HitRate@$K$ for a single target) and N@$K$ is NDCG@$K$. Bold: best; underline: second best.}
\label{tab:kuairand1k_best_metrics}
\footnotesize
\setlength{\tabcolsep}{4pt}
\resizebox{\textwidth}{!}{%
\begin{tabular}{l | c | c | cccc | cccc | c}
\toprule
\textbf{Method} & \textbf{ID} & \textbf{Combined} $\uparrow$ & \textbf{R@5} & \textbf{R@10} & \textbf{R@20} & \textbf{R@50} & \textbf{N@5} & \textbf{N@10} & \textbf{N@20} & \textbf{N@50} & \textbf{MRR} \\
\midrule
Initial model   & ---  & $2.268$ & $0.112$ & $0.187$ & $0.285$ & $0.416$ & $0.070$ & $0.095$ & $0.119$ & $0.146$ & $0.081$ \\
\randparam{}    & C118 & $2.584$ & \underline{$0.138$} & $0.215$ & $0.306$ & $0.430$ & \underline{$0.088$} & \underline{$0.113$} & $0.136$ & $0.160$ & $0.095$ \\
\stochllm{}     & C084 & $2.524$ & $0.128$ & $0.198$ & $0.298$ & $0.421$ & $0.086$ & $0.109$ & $0.134$ & $0.159$ & \underline{$0.096$} \\
\localgreedy{}  & C048 & $2.495$ & $0.134$ & \underline{$0.222$} & $0.308$ & $0.423$ & $0.081$ & $0.110$ & $0.131$ & $0.154$ & $0.088$ \\
\heuradaptive{} & C148 & \underline{$2.633$} & $0.128$ & $0.215$ & \underline{$0.320$} & \underline{$0.465$} & $0.084$ & $0.112$ & \underline{$0.138$} & \underline{$0.167$} & \underline{$0.096$} \\
\midrule
\textbf{\sysname{}} & C229 & \textbf{2.949} & \textbf{0.155} & \textbf{0.241} & \textbf{0.344} & \textbf{0.468} & \textbf{0.103} & \textbf{0.131} & \textbf{0.156} & \textbf{0.181} & \textbf{0.111} \\
\bottomrule
\end{tabular}}
\end{table*}

\begin{table}[t]
\centering
\caption{\textbf{KuaiRand-1K: best combined score after $N$ trials} (initial model: $2.268$).}
\label{tab:kuairand1k_budget}
\footnotesize
\setlength{\tabcolsep}{4.5pt}
\resizebox{.7\linewidth}{!}{%
\begin{tabular}{l | cccccc}
\toprule
\textbf{Method} & \textbf{@20} & \textbf{@50} & \textbf{@100} & \textbf{@150} & \textbf{@200} & \textbf{@250} \\
\midrule
\randparam{}    & \textbf{2.582} & \textbf{2.582} & \underline{$2.582$} & $2.584$ & $2.584$ & $2.584$ \\
\stochllm{}     & $2.423$ & $2.423$ & $2.524$ & $2.524$ & $2.524$ & $2.524$ \\
\localgreedy{}  & $2.422$ & \underline{$2.495$} & $2.495$ & $2.495$ & $2.495$ & $2.495$ \\
\heuradaptive{} & $2.366$ & $2.366$ & $2.453$ & \underline{$2.633$} & \underline{$2.633$} & \underline{$2.633$} \\
\midrule
\textbf{\sysname{}} & \underline{$2.441$} & $2.441$ & \textbf{2.708} & \textbf{2.880} & \textbf{2.880} & \textbf{2.949} \\
\bottomrule
\end{tabular}}
\end{table}

We evaluate \sysname{} against all baselines on the sequential retrieval task. As shown in Table~\ref{tab:kuairand1k_best_metrics}, \sysname{}'s best candidate, C229 (discovered at trial 229 of 250), achieves a combined score of $2.949$. This substantially outperforms both the strongest baseline, \heuradaptive{} ($2.633$, $+12.0\%$), and the HSTU baseline ($2.268$, $+30.0\%$). Moreover, C229 ranks first across every individual metric---Recall (R@K), NDCG (N@K), and MRR---improving R@10 from $0.187$ to $0.241$ ($+29.4\%$), N@10 from $0.095$ to $0.131$ ($+37.7\%$), and MRR from $0.081$ to $0.111$ ($+37.7\%$) over HSTU.

Table~\ref{tab:kuairand1k_budget} compares the best candidates discovered under varying trial budgets. \sysname{} takes the lead by the 100-trial budget ($2.708$) and sustains continuous improvement through the full 250-trial horizon. Notably, even without the explicit stagnation-detection or backtracking mechanisms used by search-signal-driven agents, \sysname{} avoids premature convergence and discovers its peak candidate at trial 229. In contrast, all baselines plateau much earlier---at 50 trials for \localgreedy{}, 100 trials for \stochllm{}, and 150 trials for \randparam{} and \heuradaptive{}. This demonstrates the ability of \sysname{} to conduct long-horizon research and consistently improve the model performance.

\paragraph{What the best candidates discover.}
The search first compounds several hypotheses---recency-biased attention masking, embedding-noise regularization, contextual temperature scaling, and length-calibrated dynamic temperature---into a composition branch that reaches $2.880$ (\texttt{C141}) by trial 139. The final champion comes from a different route: in batch 22, an \textsc{Explore} for a new hypothesis on multi-step terminal supervision starts from the initial baseline rather than the accumulated stack, and reaches $2.949$ with a single change to the training objective. \texttt{C229} keeps the HSTU encoder, scoring head, and hyperparameters untouched and replaces all-position next-item cross-entropy with supervision on the last five valid positions, each trained to predict the final target with recency weights $[1/16, 1/8, 1/4, 1/2, 1]$. This trajectory illustrates both mechanisms: composition advances the frontier, and the option to explore from the initial baseline lets a simple, orthogonal idea be tested without interference from an accumulated stack.
Figure~\ref{fig:lineage_kuairand1k} in Appendix~\ref{app:lineage_kuairand1k} shows the champion lineage graph of \sysname{} on KuaiRand-1K.

\subsection{KuaiRand-27K}
\label{subsec:kuairand27k_analysis}

\begin{table*}[t]
\centering
\caption{\textbf{KuaiRand-27K: best candidate of each method.} R@$K$ is Recall@$K$ (equal to HitRate@$K$ for a single target) and N@$K$ is NDCG@$K$. Bold: best; underline: second best among single-arm methods (ties are all bolded).}
\label{tab:kuairand27k_best_metrics}
\footnotesize
\setlength{\tabcolsep}{4pt}
\resizebox{\textwidth}{!}{%
\begin{tabular}{l | c | c | cccc | cccc | c}
\toprule
\textbf{Method} & \textbf{ID} & \textbf{Combined} $\uparrow$ & \textbf{R@5} & \textbf{R@10} & \textbf{R@20} & \textbf{R@50} & \textbf{N@5} & \textbf{N@10} & \textbf{N@20} & \textbf{N@50} & \textbf{MRR} \\
\midrule
Initial model   & ---  & $1.613$ & $0.084$ & $0.127$ & $0.180$ & $0.270$ & $0.056$ & $0.069$ & $0.083$ & $0.101$ & $0.061$ \\
\randparam{}    & C150 & \textbf{1.924} & \textbf{0.102} & \underline{$0.143$} & \textbf{0.199} & \textbf{0.295} & \underline{$0.072$} & \underline{$0.085$} & \textbf{0.099} & \textbf{0.118} & \textbf{0.077} \\
\stochllm{}     & C017 & $1.700$ & $0.089$ & $0.130$ & $0.183$ & $0.275$ & $0.061$ & $0.074$ & $0.087$ & $0.105$ & $0.066$ \\
\localgreedy{}  & C067 & $1.733$ & $0.091$ & $0.133$ & $0.186$ & $0.278$ & $0.062$ & $0.076$ & $0.089$ & $0.107$ & $0.067$ \\
\heuradaptive{} & C202 & $1.831$ & $0.096$ & $0.140$ & $0.193$ & \underline{$0.283$} & $0.067$ & $0.081$ & $0.094$ & $0.112$ & $0.072$ \\
\midrule
\textbf{\sysname{}} & C250 & \underline{$1.918$} & \textbf{0.102} & \textbf{0.145} & \underline{$0.196$} & $0.282$ & \textbf{0.073} & \textbf{0.086} & \textbf{0.099} & \underline{$0.116$} & \textbf{0.077} \\
\midrule
\emph{\sysname{} + \randparam{}}$^{*}$ & C250+C150 & $2.050$ & $0.111$ & $0.151$ & $0.203$ & $0.293$ & $0.080$ & $0.093$ & $0.106$ & $0.124$ & $0.084$ \\
\bottomrule
\end{tabular}}
\vspace{1mm}
\parbox{\textwidth}{\footnotesize $^{*}$Post-hoc: \randparam{}'s flags (\texttt{C150}) applied unchanged to \sysname{}'s code (\texttt{C250}), trained for all 101 epochs; excluded from the ranking.}
\end{table*}

\begin{table}[t]
\centering
\caption{\textbf{KuaiRand-27K: best combined score after $N$ trials} (initial model: $1.613$).}
\label{tab:kuairand27k_budget}
\footnotesize
\setlength{\tabcolsep}{4.5pt}
\resizebox{.7\linewidth}{!}{%
\begin{tabular}{l | cccccc}
\toprule
\textbf{Method} & \textbf{@20} & \textbf{@50} & \textbf{@100} & \textbf{@150} & \textbf{@200} & \textbf{@250} \\
\midrule
\randparam{}    & \textbf{1.801} & \underline{$1.801$} & \textbf{1.883} & \textbf{1.924} & \textbf{1.924} & \textbf{1.924} \\
\stochllm{}     & $1.700$ & $1.700$ & $1.700$ & $1.700$ & $1.700$ & $1.700$ \\
\localgreedy{}  & $1.716$ & $1.721$ & $1.733$ & $1.733$ & $1.733$ & $1.733$ \\
\heuradaptive{} & \underline{$1.728$} & $1.737$ & $1.793$ & $1.793$ & $1.831$ & $1.831$ \\
\midrule
\textbf{\sysname{}} & $1.684$ & \textbf{1.848} & \underline{$1.867$} & \underline{$1.875$} & \underline{$1.908$} & \underline{$1.918$} \\
\bottomrule
\end{tabular}}
\end{table}

We evaluate \sysname{} against all baselines on the KuaiRand-27K sequential retrieval task. As shown in Table~\ref{tab:kuairand27k_best_metrics}, \sysname{}'s best candidate, \texttt{C250} (discovered at trial 250 of 250), achieves a combined score of $1.918$, outperforming the initial FuXi-Linear baseline ($1.613$) by $+18.9\%$. Among all LLM-based agents, \sysname{} ranks first, outperforming \heuradaptive{} ($1.831$) by $+4.7\%$, \localgreedy{} ($1.733$) by $+10.6\%$, and \stochllm{} ($1.700$) by $+12.8\%$. While \randparam{} ($1.924$) slightly outperforms \sysname{} on the combined score due to stronger deeper-cutoff metrics (R@20, R@50, and N@50), \sysname{} leads on top-rank metrics---R@10 ($0.145$ vs.\ $0.143$), N@5 ($0.073$ vs.\ $0.072$), and N@10 ($0.086$ vs.\ $0.085$)---and ties for first on R@5 ($0.102$), N@20 ($0.099$), and MRR ($0.077$). Notably, \randparam{}'s best candidate achieves this gain by substantially increasing model capacity (both depth and width), whereas \sysname{} keeps model complexity nearly unchanged and focuses on structural changes. We analyze the comparison in detail below.

Table~\ref{tab:kuairand27k_budget} compares the best candidates discovered under varying trial budgets. \sysname{} takes the lead over every LLM baseline---and even surpasses \randparam{}---by the 50-trial budget ($1.848$), and sustains continuous improvement across the entire 250-trial horizon ($1.848 \to 1.867 \to 1.875 \to 1.908 \to 1.918$). Notably, similar to the observation in Kuairand-1K, even without the explicit stagnation-detection or backtracking mechanisms, \sysname{} avoids premature convergence and discovers its peak candidate at trial 250. In contrast, all baselines plateau earlier---at 20 trials for \stochllm{}, 100 trials for \localgreedy{}, 150 trials for \randparam{}, and 200 trials for \heuradaptive{}.

\paragraph{What the best candidate discovers.}
The search first composes three \textsc{Explore} roots within the first 21 trials to reach $1.848$; later, three distinct branches converge through two \textsc{Compose} steps into the final champion, \texttt{C250} (Appendix~\ref{app:lineage_kuairand27k}). \texttt{C250} retains the default model capacity, learning rate, and number of negatives, inheriting only code-level temperature ($0.04$) and dropout ($0.3$) settings from a \textsc{Tune} ancestor (\texttt{C157}). On top of this base, it integrates seven complementary mechanisms: (i)~pad-masked retention with decay transitions zeroed across padding; (ii)~a multi-frequency $\log\Delta t$ temporal kernel with piecewise log-linear session-gap gating; (iii)~inter-channel LayerNorm harmonization; (iv)~decoupled direction and log-magnitude item/user representations; (v)~self-paced hard-negative weighting; (vi)~margin-gated, frequency-compensated negative regularization; and (vii)~soft-margin negative scaling by candidate-pool size.

\paragraph{Structural and capacity gains are complementary.}
Whereas \sysname{} discovers algorithmic improvements at fixed capacity, \randparam{} improves performance primarily by relieving underfitting---using a $6.6\times$ higher learning rate, $+50\%$ depth, $+25\%$ width, and twice as many negatives (Appendix~\ref{app:kuairand27k_hparams}). Applying \randparam{}'s exact flags (\texttt{C150}) unchanged to \texttt{C250}'s code yields a combined score of $2.050$ after 101 epochs, improving by $+0.132$ over \texttt{C250} and by $+0.125$ ($+6.5\%$) over \randparam{} alone. This confirms that agent-driven architectural discovery and conventional capacity/optimization tuning capture largely orthogonal gains.
Figure~\ref{fig:lineage_kuairand27k} in Appendix~\ref{app:lineage_kuairand27k} shows the champion lineage graph of \sysname{} on KuaiRand-27K.

\subsection{KuaiRec}
\label{subsec:kuairec_analysis}

\begin{table}[t]
\centering
\caption{\textbf{KuaiRec: best candidate of each method.} Combined $= 10\,\mathrm{XAUC} - \mathrm{MAE}$ (s).}
\label{tab:kuairec_best_metrics}
\footnotesize
\setlength{\tabcolsep}{6pt}
\resizebox{.6\linewidth}{!}{%
\begin{tabular}{l | c | ccc}
\toprule
\textbf{Method} & \textbf{ID} & \textbf{Combined} $\uparrow$ & \textbf{XAUC} $\uparrow$ & \textbf{MAE (s)} $\downarrow$ \\
\midrule
Initial model   & ---  & $0.832$ & $0.548$ & $4.651$ \\
\randparam{}    & C156 & $1.400$ & $0.589$ & $4.494$ \\
\stochllm{}     & C190 & $2.185$ & $0.639$ & \underline{$4.203$} \\
\localgreedy{}  & C245 & $1.939$ & $0.619$ & $4.251$ \\
\heuradaptive{} & C228 & \textbf{2.534} & \textbf{0.656} & \textbf{4.026} \\
\midrule
\textbf{\sysname{}} & C222 & \underline{$2.226$} & \underline{$0.645$} & $4.221$ \\
\bottomrule
\end{tabular}}
\end{table}

\begin{table}[t]
\centering
\caption{\textbf{KuaiRec: best combined score after $N$ trials} (initial model: $0.832$).}
\label{tab:kuairec_budget}
\footnotesize
\setlength{\tabcolsep}{4.5pt}
\resizebox{.7\linewidth}{!}{%
\begin{tabular}{l | cccccc}
\toprule
\textbf{Method} & \textbf{@20} & \textbf{@50} & \textbf{@100} & \textbf{@150} & \textbf{@200} & \textbf{@250} \\
\midrule
\randparam{}    & $0.941$ & $1.146$ & $1.231$ & $1.231$ & $1.400$ & $1.400$ \\
\stochllm{}     & \textbf{1.795} & \underline{$1.981$} & $1.983$ & $2.001$ & \underline{$2.185$} & $2.185$ \\
\localgreedy{}  & \underline{$1.611$} & $1.738$ & $1.870$ & $1.926$ & $1.926$ & $1.939$ \\
\heuradaptive{} & $0.869$ & \textbf{2.395} & \textbf{2.420} & \textbf{2.477} & \textbf{2.514} & \textbf{2.534} \\
\midrule
\textbf{\sysname{}} & $1.070$ & $1.815$ & \underline{$2.031$} & \underline{$2.082$} & $2.140$ & \underline{$2.226$} \\
\bottomrule
\end{tabular}}
\end{table}

We evaluate \sysname{} against all baselines on the KuaiRec watch-time prediction task. As shown in Table~\ref{tab:kuairec_best_metrics}, \sysname{}'s best candidate, \texttt{C222} (discovered at trial 222 of 250), achieves a combined score of $2.226$---a $+1.394$ improvement over the initial EGMN baseline ($0.832$)---by raising XAUC by $17.6\%$ ($0.548 \to 0.645$) and reducing MAE by $9.3\%$ ($4.651 \to 4.221$\,s). Across all methods, \sysname{} finishes second overall, outperforming \stochllm{} ($2.185$), \localgreedy{} ($1.939$), and \randparam{} ($1.400$), while trailing \heuradaptive{} ($2.534$) by $12.2\%$ ($-0.308$). On individual metrics, \sysname{} ranks second in XAUC ($0.645$) and third in MAE ($4.221$\,s, slightly behind \stochllm{}'s $4.203$\,s).

Table~\ref{tab:kuairec_budget} compares the best candidates discovered under varying trial budgets. \sysname{} improves steadily across every budget checkpoint ($1.070 \to 1.815 \to 2.031 \to 2.082 \to 2.140 \to 2.226$), taking second place at 100 and 150 trials before reclaiming it from \stochllm{} in the final 50 trials. Consistent with the other tasks, \sysname{} sustains progress through trial 222 without explicit stagnation detection or backtracking, whereas \randparam{} and \stochllm{} plateau by 200 trials. 

\paragraph{What the best candidate discovers.}
\texttt{C222} retains EGMN's original hyperparameters and composes four architectural and objective-level mechanisms: (i)~sigmoid scale-gating of dense side features; (ii)~target-as-query multi-head cross-attention over the interaction history with head-specific temperatures, key-norm scaling, and a target-adaptive logarithmic interval-decay bias; (iii)~context-conditioned RMS-norm equalization between the concatenated sparse+history representation and dense features; and (iv)~a composite loss combining Huberized Gaussian location NLL, category-stratified inverse-density re-weighting, and user-tenure-weighted dispersion regularization.

\paragraph{Why \heuradaptive{} leads.}
\heuradaptive{} establishes its lead within the first 50 trials ($2.395$ vs.\ $1.815$), driven by two parallel batch-3 input-representation edits under its \emph{Representation \& Input Geometry} lens: per-field/per-token LayerNorm with FiLM modulation on \texttt{C026} ($1.633 \to 1.975$, $+0.34$), immediately surpassed on a parallel branch (\texttt{C024}) by per-field RMSNorm on all sparse and history embeddings combined with projected LayerNorm scaling of dense features and cross-modal gating (\texttt{C040}, $0.930 \to 2.395$, $+0.42$ over the prior best). Because \heuradaptive{} follows a fixed lens rotation, it is guaranteed to explore input-representation edits early in the search. Although \sysname{} discovers dense-feature gating in batch~2 ($+0.87$ over baseline, to $1.702$) and coarse two-group cross-modal RMS-norm equalization from batch~11 (\texttt{C113} $+0.023$, \texttt{C135} $+0.012$), it never attempts per-field normalization across sparse and history inputs ($0/250$ trials). Consequently, even though \sysname{} makes stronger post-50 progress ($+0.41$ vs.\ $+0.14$), the gap persists.
Figure~\ref{fig:lineage_kuairec} in Appendix~\ref{app:lineage_kuairec} shows the champion lineage graph of \sysname{} on KuaiRec.

\subsection{Cross-Validated Re-evaluation}
\label{subsec:cv}

\begin{table}[t]
\centering
\caption{\textbf{5-fold cross-validation} of each method's champion configuration (combined score, mean $\pm$ std over folds). Bold: best; underline: second best. KuaiRand-1K and KuaiRand-27K use user-disjoint splits with seen-item filtering; KuaiRec uses interaction-level splits.}
\label{tab:cv}
\footnotesize
\setlength{\tabcolsep}{4pt}
\resizebox{.7\linewidth}{!}{%
\begin{tabular}{l | c c c}
\toprule
\textbf{Method} & \textbf{KuaiRand-1K} & \textbf{KuaiRand-27K} & \textbf{KuaiRec} \\
\midrule
Baseline & $2.242 \pm 0.158$ & $1.561 \pm 0.036$ & $0.832 \pm 0.013$ \\
\randparam{} & \underline{$2.281 \pm 0.186$} & \underline{$1.798 \pm 0.102$} & $0.701 \pm 0.408$ \\
\stochllm{} & $2.242 \pm 0.237$ & $1.638 \pm 0.054$ & $2.133 \pm 0.029$ \\
\localgreedy{} & $2.101 \pm 0.231$ & $1.596 \pm 0.050$ & $1.641 \pm 0.234$ \\
\heuradaptive{} & $2.232 \pm 0.178$ & $1.630 \pm 0.057$ & $\mathbf{2.502 \pm 0.015}$ \\
\midrule
\textbf{\sysname{}} & $\mathbf{2.812 \pm 0.238}$ & $\mathbf{1.828 \pm 0.066}$ & \underline{$2.151 \pm 0.029$} \\
\bottomrule
\end{tabular}}
\vspace{1mm}
\parbox{\linewidth}{\footnotesize Mean $\pm$ sample std (ddof=1) of the combined score over 5 folds. Full per-metric breakdowns are provided in Appendix~\ref{app:cv_results} (Tables~\ref{tab:cv_kuairand1k}--\ref{tab:cv_kuairec}).}
\end{table}

Because autonomous research agents iteratively select candidates using feedback from a fixed benchmark split over $250$ trials, a key concern is whether the discovered champions genuinely generalize or merely overfit to the search-time test partition. To rule out test-set overfitting and verify the robustness of each method's discovered changes, we retrain and evaluate every champion configuration from scratch under 5-fold cross-validation across all three benchmarks, using user-disjoint splits for KuaiRand-1K and KuaiRand-27K, and interaction-level splits for KuaiRec. Table~\ref{tab:cv} reports the cross-validated combined scores; full per-metric breakdowns are deferred to Appendix~\ref{app:cv_results}.

As shown in Table~\ref{tab:cv}, \sysname{}'s discovered changes generalize reliably across splits and unseen users. On both user-disjoint benchmarks, \sysname{} ranks first overall: on \textbf{KuaiRand-1K} ($2.812 \pm 0.238$), it outperforms every baseline on all 5/5 folds by $+0.531$ to $+0.711$; on \textbf{KuaiRand-27K} ($1.828 \pm 0.066$), it overtakes \randparam{} ($1.798 \pm 0.102$) on 4/5 folds with $2.4\times$ lower cross-fold variance while substantially leading all LLM baselines ($1.596$--$1.638$). On \textbf{KuaiRec}, \heuradaptive{} retains the lead ($2.502 \pm 0.015$) and \sysname{} ranks second ($2.151 \pm 0.029$), ahead of \stochllm{} ($2.133$) and \localgreedy{} ($1.641$). By contrast, \randparam{} collapses below the initial baseline ($0.701 \pm 0.408$ vs.\ $1.400$ originally), confirming that pure hyperparameter tuning can severely overfit a single split, whereas \sysname{} discovers genuinely generalizable improvements.

\subsection{Production Deployment}
\label{subsec:production_deployment}

We have integrated \sysname{} into the production modeling workflow for a multi-surface user sequence model: the agent explores on a downscaled proxy, and winning candidates are promoted to the full-scale recipe. Across production campaigns, \sysname{} discovered improvements including time-aware rotary positional encoding, surface-conditioned hybrid experts, and grouped gated feature crossing, and validated discoveries have been adopted into the production model.

\section{Limitations}
\label{sec:limitations}

\paragraph{Reliable conclusions under evolving bases.}
Because \sysname{} tests hypotheses on top of increasingly strong models rather than a fixed baseline (and evaluates each trial once), translating trial outcomes into reliable hypothesis-level conclusions is difficult. First, \emph{within a refinement branch}, step-by-step deltas are path-dependent: a positive gain can merely undo an earlier regression rather than improve on the model where the branch started (e.g., on KuaiRec, H014 recovered from a degraded parent to $2.006$ while still trailing its $2.030$ starting base), whereas an early drop may reflect an incomplete implementation rather than a flawed idea. Second, \emph{across branches}, trials targeting the same hypothesis often build on different base models of varying strength, so their relative improvements are not directly comparable and are hard to aggregate into a single, general verdict. Developing principled methods to synthesize generalizable and reliable conclusions from trials conducted across different base models is an important next step.

\paragraph{Proposal--code attribution gap.}
While all reported scores and cross-validated rankings are verified by a frozen evaluator, the agent's natural-language explanations can misattribute real gains when implemented code deviates from stated intent. For example, on KuaiRand-27K, champion \texttt{C250} was credited to a scaling factor $\alpha(K_{\text{neg}})$ that collapses identically to $1.0$ at fixed $K_{\text{neg}}=128$ (the gain instead came from composing \texttt{C224} and \texttt{C218}); on KuaiRec, champion \texttt{C222} omitted $\delta^2$ in its Pseudo-Huber loss, down-weighting Gaussian NLL by $60\times$. Component-level explanations in Section~\ref{sec:results} should therefore be read as hypotheses until confirmed by diff-grounded checks or targeted ablations.

\section{Discussion}
\label{sec:discussion}

\paragraph{Explicit lineage enables human oversight and steering.}
The attribution and credit-assignment issues in Section~\ref{sec:limitations} are invisible from scalar scores alone; we uncovered them only because \sysname{} records every hypothesis, idea, verdict, base, and code diff explicitly. That same audit trail makes errors directly correctable: an expert can verify a verdict against recorded diffs and starting bases---for instance, revising a misattributed mechanism or discounting a partial recovery from a degraded parent---and override the ledger. Because every agent call is stateless, human edits take effect immediately in the next batch. Beyond error correction, experts can steer search by injecting domain hypotheses or deprioritizing directions that violate serving-latency or infrastructure constraints. While no human intervened in our benchmark campaigns, this inspectable state is designed to support lightweight engineer-in-the-loop review between batches in production settings.

\paragraph{Balancing depth and breadth in hypothesis-driven search.}
On KuaiRec, fixed lens rotation (\heuradaptive{}) discovered input normalization earlier than LLM-generated hypotheses did, yielding a stronger final model. While hypothesis-driven search excels at deep, multi-step refinement once a promising bottleneck is identified, it can under-explore orthogonal modeling axes. Periodically auditing the active hypothesis portfolio against a checklist of modeling dimensions---either preset or defined by domain experts---offers a simple way to combine hypothesis-driven depth with the systematic breadth of lens rotation. Moreover, as mentioned in Section~\ref{subsec:operators}, researchers can steer this process based on their domain experience and insights, directing the agent toward overlooked modeling axes and adjusting the depth--breadth balance as needed (e.g., favoring broad coverage early or when progress stalls, and deeper refinement once high-impact bottlenecks emerge).

\paragraph{Transferring research knowledge across tasks.}
Because \sysname{} expresses hypotheses as beliefs about modeling bottlenecks rather than task-specific code patches, validated hypotheses may transfer across datasets and architectures. Notably, both the KuaiRand-1K and KuaiRand-27K champions converged on recency and temporal-structure mechanisms despite using different backbones. Seeding new campaigns with previously validated hypotheses---and measuring the resulting gains in sample efficiency---is a promising direction for future work.

\section{Conclusion}
\label{sec:conclusion}

We presented \sysname{}, a hypothesis-driven research agent that records how research proceeds in an explicit lineage graph and governs hypotheses with deterministic rules. Under a fixed budget it is the strongest LLM agent on two sequential retrieval benchmarks, confirmed by cross-validation, while lens-rotating search wins on KuaiRec and its gains are complementary to hyperparameter tuning. Our audit shows that reliable execution does not imply valid inference; measuring evidence against external anchors and grounding verdicts in diffs are, in our view, the most pressing requirements for trustworthy autonomous ML research.

\bibliographystyle{plain}
\bibliography{references}

\newpage
\appendix

\section{Supplementary Details}
\label{app:appendix}

\subsection{Hypothesis Lifecycle and State Transitions}
\label{app:hypothesis_lifecycle}

\begin{table}[h]
\centering
\small
\caption{\textbf{Formal lifecycle states for qualitative hypotheses.}}
\label{tab:hypothesis_states}
\setlength{\tabcolsep}{6pt}
\begin{tabular}{l p{6.0cm} p{5.2cm}}
\toprule
\textbf{State} & \textbf{Operational Semantics} & \textbf{Permitted Search Scope} \\
\midrule
\textsc{Open} & Newly introduced proposition; awaiting initial empirical evaluation. & \textsc{Explore}, \textsc{Refine}, \textsc{Compose}, \textsc{Tune} \\
\textsc{Active} & Currently worth allocating budget. & \textsc{Explore}, \textsc{Refine}, \textsc{Compose}, \textsc{Tune} \\
\textsc{Weakened} & Some negative evidence, still plausible. & \textsc{Explore}, \textsc{Refine}, \textsc{Compose}, \textsc{Tune} \\
\textsc{Saturated} & No improvement above $0.02$ for 10 trials (after $\geq 6$ valued trials). & \textsc{Compose} source only \\
\textsc{Archived} & Budget paused; retained permanently for auditability. & None until \textsc{Reactivate} \\
\bottomrule
\end{tabular}
\end{table}

At the end of each batch the Hypothesis Manager emits exactly one schema-validated action for every existing hypothesis, plus optional new creations. \textsc{Create\_H} is capped at two per batch, and the manager is prompted to keep four to six allocatable hypotheses; \textsc{Keep} cannot set \textsc{Archived}; \textsc{Refine\_H} updates the statement, open question, or remaining uncertainty; \textsc{Archive} is automatically downgraded to \textsc{Weakened} unless at least two distinct mechanism interventions were tested (the \emph{Single-Trial Guard}); and \textsc{Reactivate} restores an \textsc{Archived} or \textsc{Weakened} hypothesis. \textsc{Tune} trials are excluded from evidence counts and from the archive guard. A hypothesis is deterministically marked \textsc{Saturated} under the threshold above, after which the Portfolio Constructor ranks solo proposals for it last while retaining it as a \textsc{Compose} source. There is deliberately no rejected state: archiving pauses allocation rather than declaring a proposition false.

\subsection{Baselines}
\label{app:baselines}
All methods run from scratch under an identical budget of $250$ trials ($10$ trials per batch for $25$ batches, one run per candidate), identical isolated workspaces and execution safeguards, and frozen task contracts (dataset split, evaluation metrics, batch size, and training epochs). 

\begin{itemize}
  \item \textbf{Random HParam} (\randparam{}): A non-LLM i.i.d.\ random search over each benchmark's exposed hyperparameter and architecture flags ($6$ flags on KuaiRec; $13$ shape-valid flags on KuaiRand-27K), with zero code edits and deterministic per-slot seeding.

  \item \textbf{Random LLM / Best-of-$N$} (\stochllm{}): A single-tier LLM coding agent that generates $250$ independent mutations directly from the frozen initial baseline, without a leaderboard, cross-batch memory, sibling coordination, or exploration lenses.

  \item \textbf{Memoryless Hill-Climbing} (\localgreedy{}): A Markovian single-tier agent that tracks only the single highest-scoring incumbent above the baseline and tasks every slot with refining it, without access to prior attempts, failed ideas, or runner-up candidates.

  \item \textbf{Adaptive Evolutionary Agent} (\heuradaptive{}): An AdaEvolve-inspired, candidate-anchored single-tier agent with stagnation-adaptive parent sampling. After batch~$0$, slot~$i$ of batch~$b$ is seeded with candidate $(i + b - 1) \bmod m$ from the top-$K$ leaderboard pool of size $m \le K$, where $K=5$ following an improving batch and widens to $K=8$ upon stagnation (when batch~$b-1$ produces no trial strictly exceeding the prior best measured utility, or $0.0$ for $b=1$). 
  At each batch, due to the absence of a hypothesis manager or portfolio coordinator, we add a deterministic rotation of exploration direction to prevent parallel mode collapse across candidates, establishing a strong single-tier baseline.
  Specifically, the exploration direction cycles deterministically via $(i + b) \bmod 6$ across six orthogonal lenses: (1)~\emph{representation and input geometry}, (2)~\emph{interaction topology}, (3)~\emph{capacity and depth}, (4)~\emph{regularization}, (5)~\emph{objective and loss calibration}, and (6)~\emph{optimization and signal flow}. 
  With the selected parent and exploration angle, the agent is allowed to apply any plausible changes to the parent program.
\end{itemize}

\subsection{KuaiRand-27K Hyperparameters}
\label{app:kuairand27k_hparams}

Table~\ref{tab:kuairand27k_C150_hparams} lists the exact hyperparameters of base model and the optimal hyperparameters discovered by \randparam{} (\texttt{C150}) on KuaiRand-27K. The post-hoc combination \sysname{} + \randparam{} (\texttt{C250+C150}, combined score $2.050$) applies these exact \texttt{C150} flags directly on top of \texttt{C250}'s architecture without further tuning.

\begin{table}[h]
\centering
\caption{\textbf{KuaiRand-27K: default flags (used by \sysname{} \texttt{C250}) and \randparam{} (\texttt{C150}).} \texttt{C250} additionally sets temperature $0.04$ and dropout $0.3$ in code through a \textsc{Tune} ancestor.}
\label{tab:kuairand27k_C150_hparams}
\footnotesize
\setlength{\tabcolsep}{6pt}
\resizebox{\linewidth}{!}{%
\begin{tabular}{l | c c | l}
\toprule
\textbf{Hyperparameter} & \textbf{Default} & \textbf{\randparam{} (\texttt{C150})} & \textbf{Change} \\
\midrule
\texttt{learning\_rate}        & $0.001$     & $0.006645$             & $6.6\times$; main driver relieving underfitting \\
\texttt{dropout\_rate}         & $0.5$       & $0.1272$               & $-75\%$ \\
\texttt{linear\_dropout\_rate} & $0.5$       & $0.3807$               & $-24\%$ \\
\texttt{num\_blocks}           & $4$         & $6$                    & $+50\%$ depth \\
\texttt{embedding\_dim}        & $128$       & $160$                  & $+25\%$ width \\
\texttt{num\_heads}            & $4$         & $8$                    & $2\times$ \\
\texttt{dqk} / \texttt{dv}     & $32$ / $32$ & $48$ / $20$            & total V dim $8 \times 20 = 160$ \\
\texttt{num\_negatives}        & $128$       & $256$                  & $2\times$ \\
\texttt{temperature}           & $0.05$      & $0.05237$              & $+4.7\%$ \\
\texttt{weight\_decay}         & $0.0$       & $1.151 \times 10^{-6}$ & minimal \\
\bottomrule
\end{tabular}}
\end{table}

\section{Cumulative Best Performance Curves and Champion Search Lineages}
\label{app:lineages}

For each benchmark, we pair the cumulative best performance curve (best combined score reached by each method over the $250$-trial budget) with the pruned champion search lineage of \sysname{}, which highlights the winning ancestry and the major contributing branches. In all lineage trees, each row corresponds to a research batch, node colors denote the operation (blue: \textsc{Explore}, green: \textsc{Refine}, yellow: \textsc{Compose}, red: \textsc{Tune}), dashed gray edges mark \textsc{Explore} code bases, solid edges mark explicit parents, and the thick navy path traces the final champion lineage.

\subsection{KuaiRand-1K: Performance Trajectory and Search Lineage}
\label{app:lineage_kuairand1k}

\begin{figure*}[h]
    \centering
    \includegraphics[width=0.75\textwidth, height=0.35\textheight, keepaspectratio]{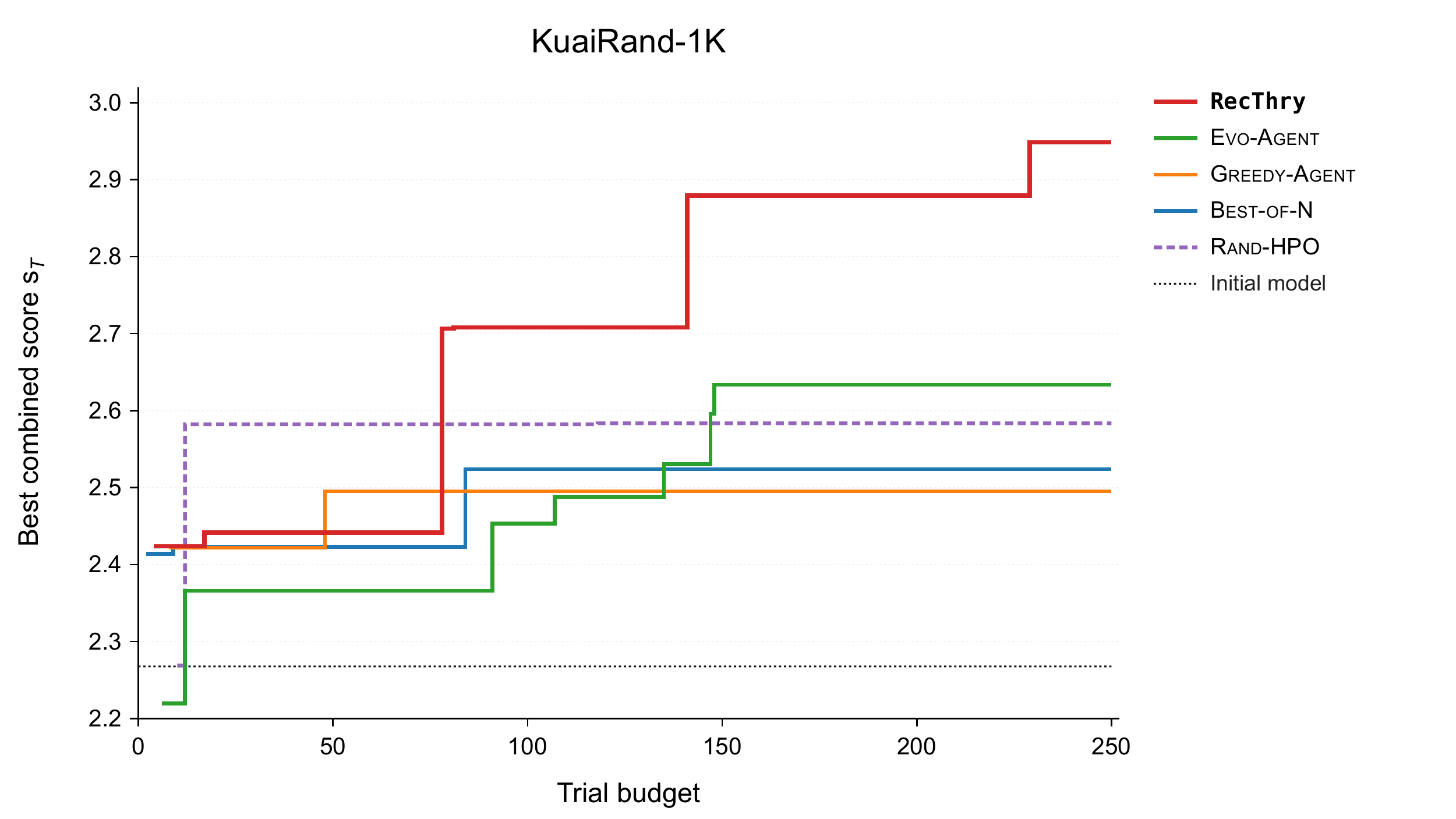}
    \caption{\textbf{KuaiRand-1K: cumulative best performance across trial budgets.} Best combined score reached by each method over $250$ trials (baseline: $2.268$).}
    \label{fig:curve_kuairand1k}
\end{figure*}

\begin{figure*}[h]
    \centering
    \includegraphics[width=\textwidth, height=0.72\textheight, keepaspectratio]{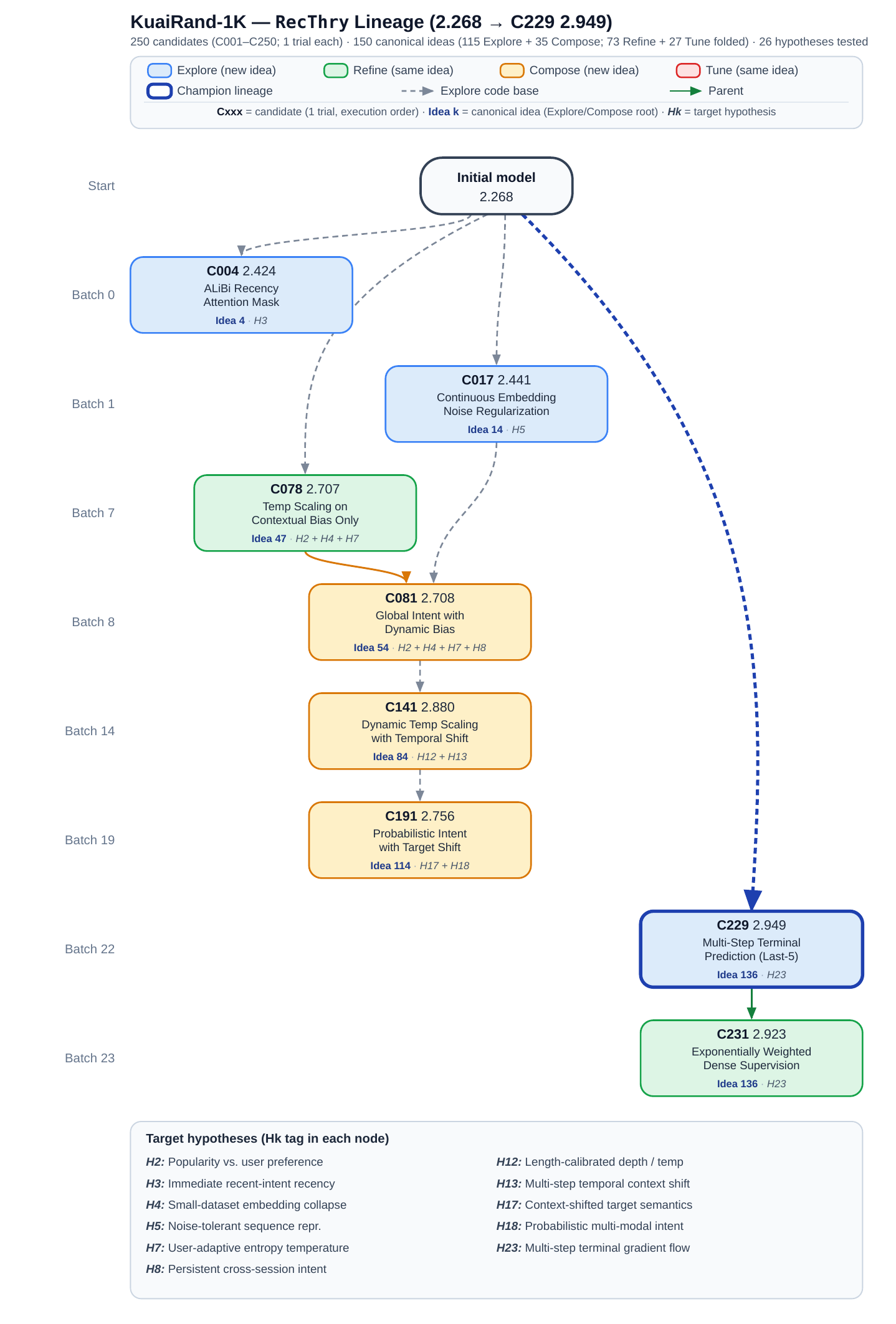}
    \caption{\textbf{Champion search lineage of \sysname{} on KuaiRand-1K} (HSTU, baseline $2.268 \to$ \texttt{C229} $2.949$).}
    \label{fig:lineage_kuairand1k}
\end{figure*}

Figure~\ref{fig:curve_kuairand1k} shows the cumulative best performance trajectory on KuaiRand-1K, and Figure~\ref{fig:lineage_kuairand1k} traces how \sysname{} progresses from the HSTU baseline ($2.268$) to its champion \texttt{C229} ($2.949$).

\paragraph{Performance Trajectory Analysis.}
Figure~\ref{fig:curve_kuairand1k} shows that \sysname{} does not lead from the start: \randparam{} reaches $2.582$ within its first $20$ trials and remains the best method through the first $50$, while \sysname{} sits at $2.441$. \sysname{} overtakes every baseline by trial $80$, when a multi-hypothesis composition reaches $2.708$ (\texttt{C081}), and extends its lead to $2.880$ by trial $139$ (\texttt{C141}), already $+0.25$ above the final score of every baseline. A final jump at trial $222$ brings it to $2.949$ (\texttt{C229}), $+0.316$ above the strongest baseline, \heuradaptive{} ($2.633$).

\paragraph{Search Lineage and Composition.}
As traced in Figure~\ref{fig:lineage_kuairand1k}, the progression to \texttt{C229} unfolds in two phases. First, two early \textsc{Explore} roots---recency-biased ALiBi attention masking (\texttt{C004}, $2.424$) and continuous embedding-noise regularization (\texttt{C017}, $2.441$)---seed a multi-hypothesis composition branch that successively adds contextual bias temperature scaling (\texttt{C078}, $2.707$), a global-intent dynamic bias (\texttt{C081}, $2.708$), and length-calibrated dynamic temperature scaling with a temporal context shift (\texttt{C141}, $2.880$). Further stacking on this branch stalls (\texttt{C191}, $2.756$). Second, in batch $22$, an \textsc{Explore} for a new hypothesis on multi-step terminal supervision starts from the initial HSTU baseline rather than the accumulated stack, avoiding interference with it. This single objective-only change---supervising the last five valid positions toward the final target with recency weights $[1/16, 1/8, 1/4, 1/2, 1]$---reaches $2.949$ (\texttt{C229}; R@10 $0.241$, R@20 $0.344$) without any architectural edit; its refinement \texttt{C231} scores $2.923$.

\clearpage

\subsection{KuaiRand-27K: Performance Trajectory and Search Lineage}
\label{app:lineage_kuairand27k}

\begin{figure*}[h]
    \centering
    \includegraphics[width=0.75\textwidth, height=0.35\textheight, keepaspectratio]{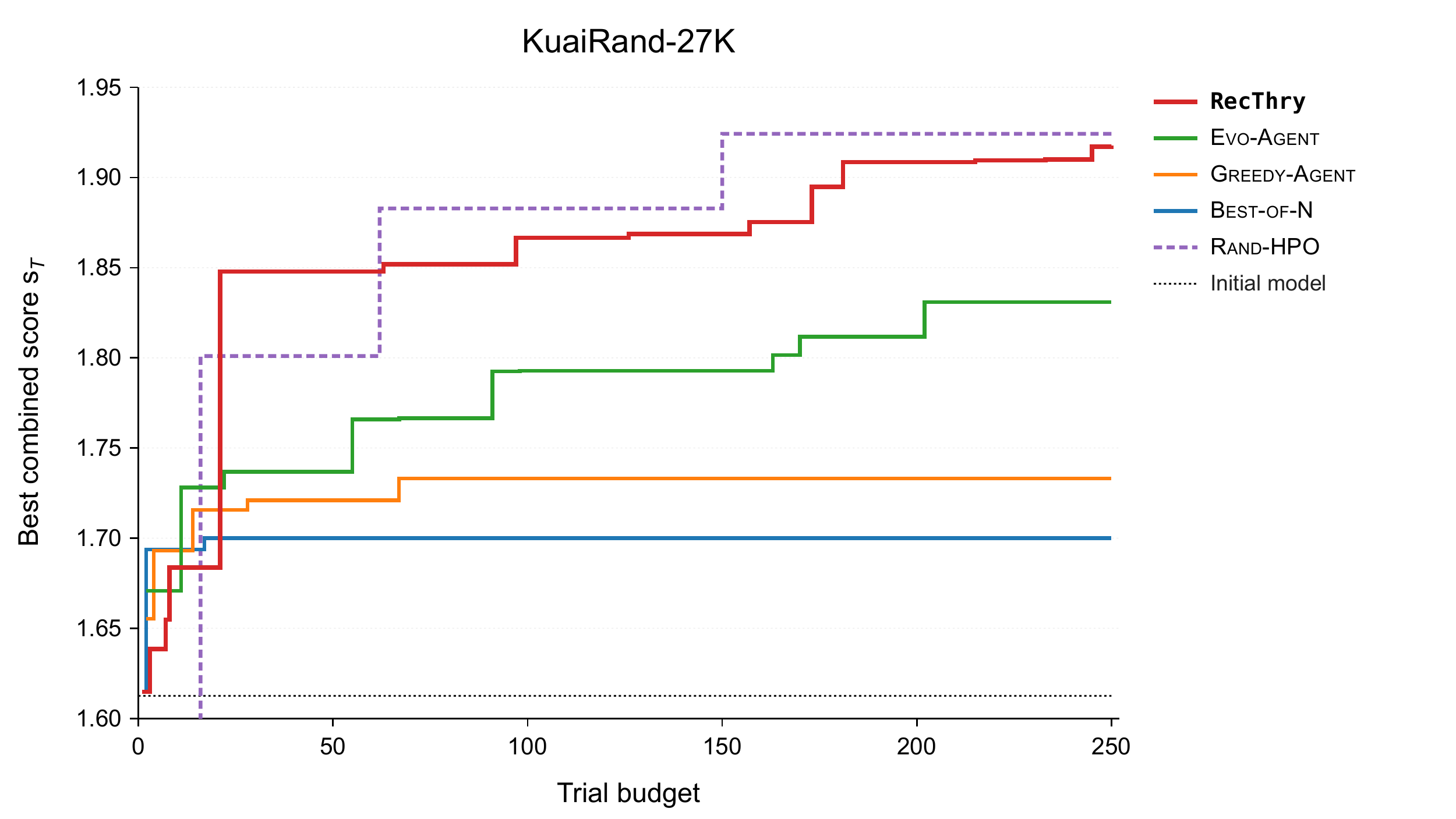}
    \caption{\textbf{KuaiRand-27K: cumulative best performance across trial budgets.} Best combined score reached by each method over $250$ trials (baseline: $1.613$).}
    \label{fig:curve_kuairand27k}
\end{figure*}

\begin{figure*}[h]
    \centering
    \includegraphics[width=\textwidth, height=0.72\textheight, keepaspectratio]{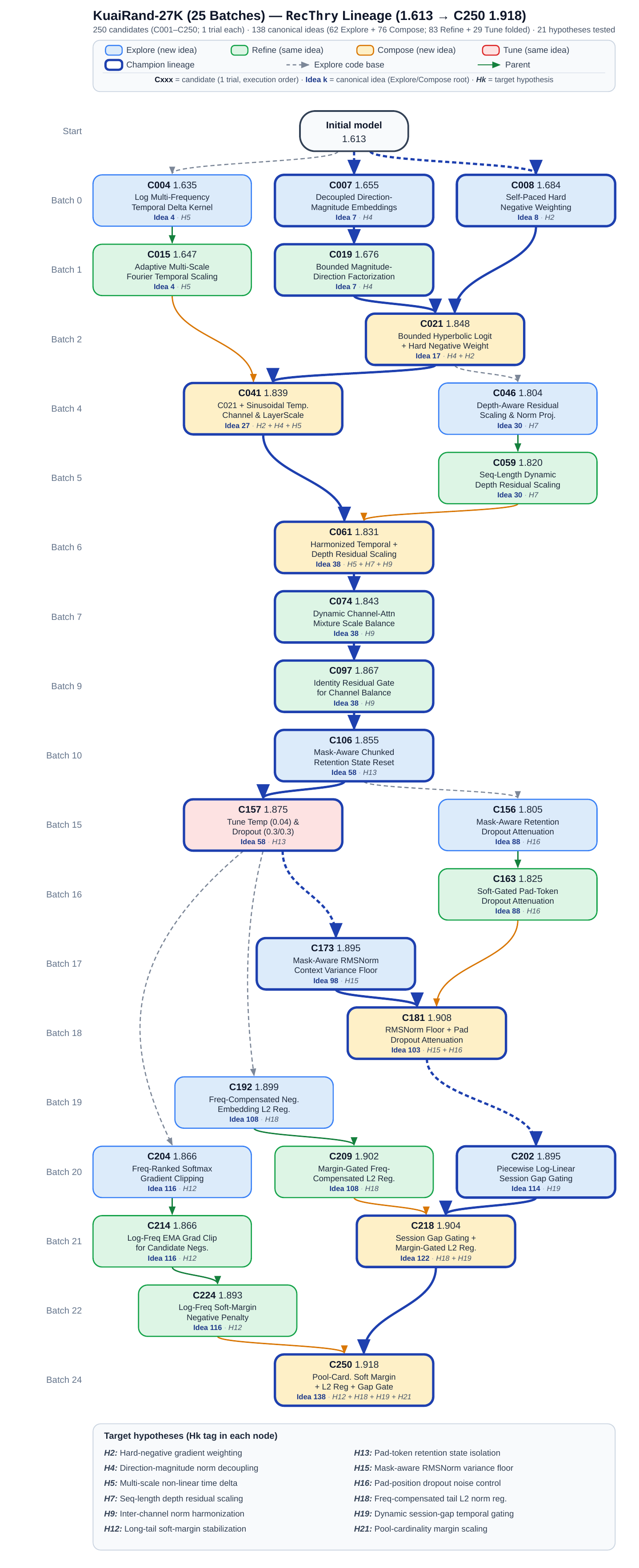}
    \caption{\textbf{Champion search lineage of \sysname{} on KuaiRand-27K} (FuXi-Linear, baseline $1.613 \to$ \texttt{C250} $1.918$).}
    \label{fig:lineage_kuairand27k}
\end{figure*}

Figure~\ref{fig:curve_kuairand27k} shows the cumulative best performance trajectory on KuaiRand-27K, and Figure~\ref{fig:lineage_kuairand27k} traces how \sysname{} progresses from the FuXi-Linear baseline ($1.613$) to its champion \texttt{C250} ($1.918$).

\paragraph{Performance Trajectory Analysis.}
In Figure~\ref{fig:curve_kuairand27k}, \sysname{} starts slowest of the LLM-based methods ($1.684$ at $20$ trials) but jumps to $1.848$ at trial $21$ when its three initial \textsc{Explore} roots are composed (\texttt{C021}). From that point it leads every other LLM-based agent at every budget, finishing ahead of \heuradaptive{} ($1.831$), \localgreedy{} ($1.733$), and \stochllm{} ($1.700$). At $50$ trials it also leads \randparam{} ($1.848$ vs.\ $1.801$), which overtakes it by $100$ trials through capacity and learning-rate scaling ($1.883$) and peaks at $1.924$. \sysname{} keeps climbing in the second half of the campaign ($1.875$ at $150$, $1.908$ at $200$) and ends at $1.918$ after $250$ trials, $0.006$ below \randparam{} while keeping the default model size.

\paragraph{Search Lineage and Composition.}
As traced in Figure~\ref{fig:lineage_kuairand27k}, the progression to \texttt{C250} unfolds in two phases. First (batches $0$--$16$), three initial \textsc{Explore} roots---multi-frequency temporal delta kernels (\texttt{C004}$\to$\texttt{C015}), decoupled direction--magnitude embeddings (\texttt{C007}$\to$\texttt{C019}), and self-paced hard-negative weighting (\texttt{C008}, $1.684$)---are composed at \texttt{C021} ($1.848$) and \texttt{C041} ($1.839$), then fused with sequence-length depth residual scaling (\texttt{C046}$\to$\texttt{C059}) into inter-channel norm harmonization (\texttt{C061}$\to$\texttt{C097}, $1.867$). Pad-masked chunked retention (\texttt{C106}) and a single \textsc{Tune} step (\texttt{C157}, $1.875$; temperature $0.04$, dropout $0.3$) complete the mid-campaign trunk. Second (batches $17$--$24$), three branches grow from \texttt{C157}: mask-aware RMSNorm with pad-dropout attenuation and piecewise log-linear session-gap gating (\texttt{C173}$\to$\texttt{C181}, $1.908$, $\to$\texttt{C202}), margin-gated frequency-compensated negative regularization (\texttt{C192}$\to$\texttt{C209}, $1.902$), and log-frequency soft-margin negative penalties (\texttt{C204}$\to$\texttt{C214}$\to$\texttt{C224}, $1.893$). Composing \texttt{C209} with \texttt{C202} yields \texttt{C218} ($1.904$), and a final \textsc{Compose} of \texttt{C224} and \texttt{C218} with candidate-pool-cardinality margin scaling yields the champion \texttt{C250} ($1.918$).

\clearpage

\subsection{KuaiRec: Performance Trajectory and Search Lineage}
\label{app:lineage_kuairec}

\begin{figure*}[h]
    \centering
    \includegraphics[width=0.75\textwidth, height=0.35\textheight, keepaspectratio]{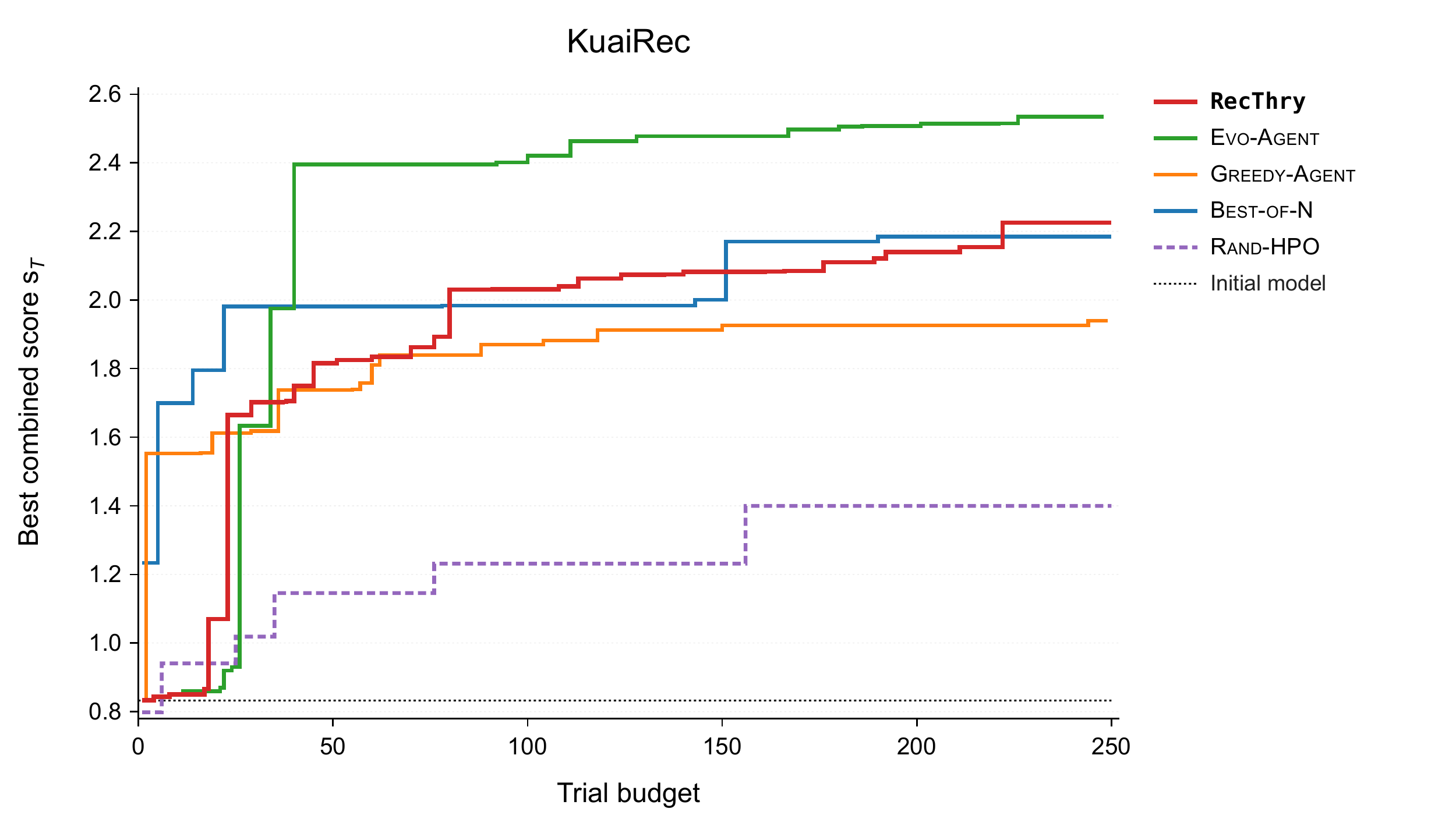}
    \caption{\textbf{KuaiRec: cumulative best performance across trial budgets.} Best combined score reached by each method over $250$ trials (baseline: $0.832$).}
    \label{fig:curve_kuairec}
\end{figure*}

\begin{figure*}[h]
    \centering
    \includegraphics[width=\textwidth, height=0.72\textheight, keepaspectratio]{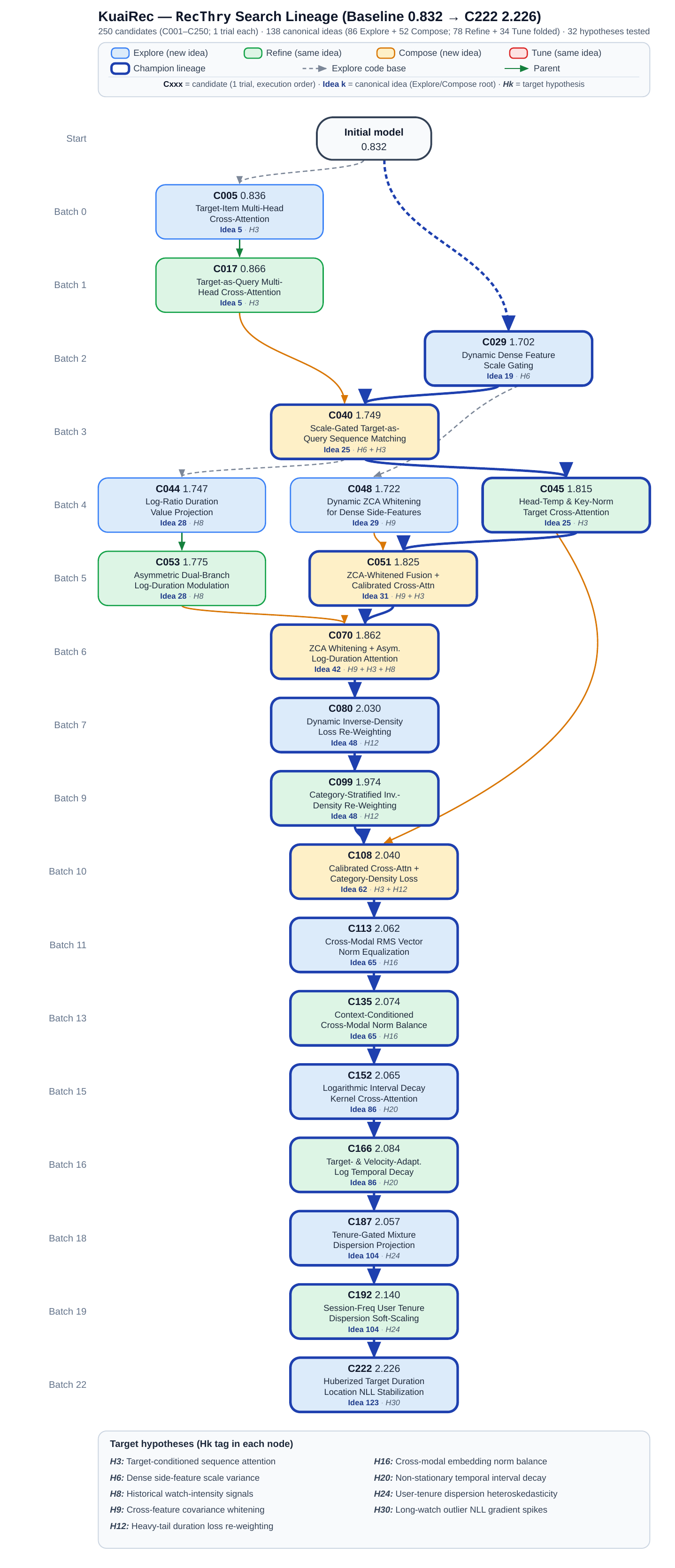}
    \caption{\textbf{Champion search lineage of \sysname{} on KuaiRec} (EGMN, baseline $0.832 \to$ \texttt{C222} $2.226$).}
    \label{fig:lineage_kuairec}
\end{figure*}

Figure~\ref{fig:curve_kuairec} shows the cumulative best performance trajectory on KuaiRec, and Figure~\ref{fig:lineage_kuairec} traces how \sysname{} progresses from the EGMN baseline ($0.832$) to its champion \texttt{C222} ($2.226$).

\paragraph{Performance Trajectory Analysis.}
Figure~\ref{fig:curve_kuairec} shows that \heuradaptive{} pulls ahead within the first $35$ trials, largely driven by its early adoption of per-field input normalization, and leads at every budget thereafter. \sysname{} starts slowly ($1.070$ at $20$ trials, behind \stochllm{} and \localgreedy{}) but improves steadily: it overtakes \stochllm{} by $100$ trials ($2.031$ vs.\ $1.983$) and stays ahead of \localgreedy{} and \randparam{} for the rest of the campaign. \stochllm{} briefly regains the lead over \sysname{} around $200$ trials ($2.185$ vs.\ $2.140$), before \sysname{}'s final champion at trial $222$ lifts it to $2.226$, second only to \heuradaptive{} ($2.534$).

\paragraph{Search Lineage and Composition.}
As traced in Figure~\ref{fig:lineage_kuairec}, the progression to \texttt{C222} unfolds in two phases. First (batches $0$--$10$), parallel \textsc{Explore} roots on target-conditioned cross-attention over the interaction history (\texttt{C005}$\to$\texttt{C017}) and dynamic dense-feature scale gating (\texttt{C029}, $1.702$) are composed at \texttt{C040} ($1.749$). The search then branches into calibrated target cross-attention (\texttt{C045}, $1.815$), ZCA whitening of dense features (\texttt{C048}), and asymmetric log-duration modulation (\texttt{C044}$\to$\texttt{C053}), fuses these branches through \texttt{C051} and \texttt{C070} ($1.862$), and introduces category-stratified inverse-density loss re-weighting (\texttt{C080}$\to$\texttt{C099}), which is composed back with \texttt{C045} at \texttt{C108} ($2.040$). Second (batches $11$--$22$), the agent stacks context-conditioned cross-modal RMS norm equalization (\texttt{C113}$\to$\texttt{C135}, $2.074$), target- and velocity-adaptive logarithmic interval decay (\texttt{C152}$\to$\texttt{C166}, $2.084$), user-tenure-weighted dispersion regularization (\texttt{C187}$\to$\texttt{C192}, $2.140$), and finally a Huberized Gaussian location NLL (\texttt{C222}), reaching $2.226$ (XAUC $0.645$, MAE $4.221$\,s).

\section{Per-metric 5-Fold Cross Validation Results}
\label{app:cv_results}

\begin{table*}[h]
\centering
\caption{\textbf{KuaiRand-1K: per-metric 5-fold user-disjoint CV} (mean $\pm$ sample std, unseen-item filtered). Bold: best; underline: second best. \sysname{} ranks first on all 10 metrics.}
\label{tab:cv_kuairand1k}
\footnotesize
\setlength{\tabcolsep}{3pt}
\resizebox{\textwidth}{!}{%
\begin{tabular}{l | c | c | cccc | cccc | c}
\toprule
\textbf{Method} & \textbf{ID} & \textbf{Comb} $\uparrow$ & \textbf{R@5} & \textbf{R@10} & \textbf{R@20} & \textbf{R@50} & \textbf{N@5} & \textbf{N@10} & \textbf{N@20} & \textbf{N@50} & \textbf{MRR} \\
\midrule
Baseline & --- & $2.242\pm0.158$ & $0.114\pm0.010$ & $0.182\pm0.014$ & $0.283\pm0.012$ & $0.394\pm0.026$ & $0.073\pm0.006$ & $0.095\pm0.008$ & \underline{$0.121\pm0.007$} & $0.143\pm0.010$ & $0.082\pm0.006$ \\
\randparam{} & C118 & \underline{$2.281\pm0.186$} & $0.110\pm0.024$ & $0.181\pm0.025$ & $0.275\pm0.026$ & $0.392\pm0.028$ & \underline{$0.074\pm0.011$} & \underline{$0.097\pm0.011$} & \underline{$0.121\pm0.012$} & \underline{$0.144\pm0.010$} & \underline{$0.085\pm0.006$} \\
\stochllm{} & C084 & $2.242\pm0.237$ & \underline{$0.120\pm0.027$} & $0.184\pm0.022$ & \underline{$0.284\pm0.019$} & $0.397\pm0.017$ & \underline{$0.074\pm0.017$} & $0.095\pm0.015$ & $0.120\pm0.011$ & $0.142\pm0.011$ & $0.081\pm0.012$ \\
\localgreedy{} & C048 & $2.101\pm0.231$ & $0.098\pm0.018$ & $0.164\pm0.019$ & $0.264\pm0.032$ & $0.401\pm0.024$ & $0.064\pm0.013$ & $0.085\pm0.013$ & $0.110\pm0.012$ & $0.137\pm0.013$ & $0.076\pm0.011$ \\
\heuradaptive{} & C148 & $2.232\pm0.178$ & $0.110\pm0.013$ & \underline{$0.191\pm0.032$} & $0.277\pm0.031$ & \underline{$0.409\pm0.014$} & $0.068\pm0.008$ & $0.094\pm0.012$ & $0.116\pm0.010$ & $0.142\pm0.006$ & $0.078\pm0.008$ \\
\midrule
\textbf{\sysname{}} & C229 & $\mathbf{2.812\pm0.238}$ & $\mathbf{0.144\pm0.017}$ & $\mathbf{0.228\pm0.013}$ & $\mathbf{0.346\pm0.012}$ & $\mathbf{0.468\pm0.018}$ & $\mathbf{0.095\pm0.015}$ & $\mathbf{0.122\pm0.014}$ & $\mathbf{0.152\pm0.012}$ & $\mathbf{0.176\pm0.011}$ & $\mathbf{0.105\pm0.014}$ \\
\bottomrule
\end{tabular}}
\end{table*}

\begin{table*}[h]
\centering
\caption{\textbf{KuaiRand-27K: per-metric 5-fold user-disjoint CV} (mean $\pm$ sample std, unseen-item filtered, 101 epochs). Bold: best; underline: second best (determined prior to rounding). \sysname{} ranks first on 9 of 10 metrics.}
\label{tab:cv_kuairand27k}
\footnotesize
\setlength{\tabcolsep}{3pt}
\resizebox{\textwidth}{!}{%
\begin{tabular}{l | c | c | cccc | cccc | c}
\toprule
\textbf{Method} & \textbf{ID} & \textbf{Comb} $\uparrow$ & \textbf{R@5} & \textbf{R@10} & \textbf{R@20} & \textbf{R@50} & \textbf{N@5} & \textbf{N@10} & \textbf{N@20} & \textbf{N@50} & \textbf{MRR} \\
\midrule
Baseline & --- & $1.561\pm0.036$ & $0.081\pm0.003$ & $0.121\pm0.005$ & $0.177\pm0.006$ & $0.266\pm0.004$ & $0.054\pm0.001$ & $0.066\pm0.002$ & $0.080\pm0.002$ & $0.098\pm0.002$ & $0.059\pm0.002$ \\
\randparam{} & C150 & \underline{$1.798\pm0.102$} & \underline{$0.093\pm0.006$} & \underline{$0.135\pm0.007$} & \underline{$0.186\pm0.008$} & $\mathbf{0.277\pm0.011}$ & \underline{$0.066\pm0.005$} & \underline{$0.079\pm0.005$} & \underline{$0.092\pm0.006$} & \underline{$0.110\pm0.006$} & \underline{$0.071\pm0.005$} \\
\stochllm{} & C017 & $1.638\pm0.054$ & $0.085\pm0.002$ & $0.126\pm0.004$ & $0.177\pm0.005$ & $0.265\pm0.007$ & $0.058\pm0.002$ & $0.071\pm0.003$ & $0.084\pm0.003$ & $0.102\pm0.003$ & $0.063\pm0.003$ \\
\localgreedy{} & C067 & $1.596\pm0.050$ & $0.082\pm0.003$ & $0.124\pm0.004$ & $0.179\pm0.007$ & $0.268\pm0.007$ & $0.055\pm0.002$ & $0.068\pm0.002$ & $0.082\pm0.003$ & $0.100\pm0.003$ & $0.061\pm0.002$ \\
\heuradaptive{} & C202 & $1.630\pm0.057$ & $0.085\pm0.005$ & $0.125\pm0.005$ & $0.180\pm0.007$ & $0.269\pm0.006$ & $0.057\pm0.003$ & $0.070\pm0.003$ & $0.084\pm0.003$ & $0.102\pm0.003$ & $0.063\pm0.002$ \\
\midrule
\textbf{\sysname{}} & C250 & $\mathbf{1.828\pm0.066}$ & $\mathbf{0.097\pm0.003}$ & $\mathbf{0.138\pm0.004}$ & $\mathbf{0.189\pm0.005}$ & \underline{$0.273\pm0.008$} & $\mathbf{0.068\pm0.003}$ & $\mathbf{0.082\pm0.003}$ & $\mathbf{0.095\pm0.004}$ & $\mathbf{0.111\pm0.004}$ & $\mathbf{0.073\pm0.003}$ \\
\bottomrule
\end{tabular}}
\end{table*}

\begin{table}[h]
\centering
\caption{\textbf{KuaiRec: per-metric 5-fold interaction-level CV} (mean $\pm$ sample std, leak-free $5\%$ validation-selected checkpoints). Bold: best; underline: second best.}
\label{tab:cv_kuairec}
\footnotesize
\setlength{\tabcolsep}{5pt}
\resizebox{.75\linewidth}{!}{%
\begin{tabular}{l | c | ccc}
\toprule
\textbf{Method} & \textbf{ID} & \textbf{Combined} $\uparrow$ & \textbf{XAUC} $\uparrow$ & \textbf{MAE (s)} $\downarrow$ \\
\midrule
Baseline & --- & $0.832 \pm 0.013$ & $0.548 \pm 0.001$ & $4.648 \pm 0.008$ \\
\randparam{} & C156 & $0.701 \pm 0.408$ & $0.541 \pm 0.038$ & $4.706 \pm 0.040$ \\
\stochllm{} & C190 & $2.133 \pm 0.029$ & $0.636 \pm 0.002$ & \underline{$4.222 \pm 0.016$} \\
\localgreedy{} & C245 & $1.641 \pm 0.234$ & $0.605 \pm 0.013$ & $4.413 \pm 0.107$ \\
\heuradaptive{} & C228 & $\mathbf{2.502 \pm 0.015}$ & $\mathbf{0.655 \pm 0.001}$ & $\mathbf{4.044 \pm 0.011}$ \\
\midrule
\textbf{\sysname{}} & C222 & \underline{$2.151 \pm 0.029$} & \underline{$0.641 \pm 0.002$} & $4.262 \pm 0.011$ \\
\bottomrule
\end{tabular}}
\end{table}

\end{document}